\documentclass[letterpaper]{article}
\usepackage[preprint]{aaai2027}
\usepackage[hyphens]{url}
\usepackage{graphicx}
\usepackage{natbib}
\usepackage{caption}
\usepackage{algorithm}
\usepackage{algorithmic}
\usepackage{newfloat}
\usepackage{listings}
\DeclareCaptionStyle{ruled}{labelfont=normalfont,labelsep=colon,strut=off}
\floatstyle{ruled}
\newfloat{listing}{tb}{lst}{}
\floatname{listing}{Listing}
\usepackage{booktabs}

\usepackage{amsmath}
\usepackage{amssymb}
\usepackage{xcolor}
\usepackage{siunitx}
\usepackage{cleveref}
\crefname{equation}{Eq.}{Eqs.}
\crefname{figure}{Fig.}{Figs.}
\crefname{table}{Table}{Tables}
\crefname{listing}{Listing}{Listings}

\title{Say What You See: Interpretable Sparse Autoencoder Gating\\for Vision-Language Hallucination Reduction}
\author{
    Yiting Liu, Zhi-Hong Deng\corresponding
}
\affiliations{
    State Key Laboratory of General Artificial Intelligence\\
    School of Intelligence Science and Technology\\
    Peking University\\
    \{arkcia, zhdeng\}@pku.edu.cn
}

\begin{document}

\maketitle

\begin{abstract}
Vision-language models hallucinate, emitting tokens whose semantics the image does not support.
Existing decoding-time corrections rely on brittle contrastive signals and provide no explicit account of what the image contains.
Such corrections require labeled data or an additional forward pass, leading to inefficiency, instability, and poor interpretability.
We propose SaySee, a label-free single-pass approach that makes image content interpretable by training a sparse autoencoder on a frozen VLM's visual activations in a self-supervised manner.
At each step, SaySee measures the coherence between the model's candidate tokens and the concepts the image actually supports before gating the output distribution toward the coherent ones.
Across four recent VLMs and two generative benchmarks, SaySee consistently outperforms seven decoding-time baselines, establishing a new Pareto frontier with substantially reduced hallucination rates while also improving object coverage.
By grounding the correction in individually meaningful features, SaySee makes hallucination reduction inherently interpretable, shifting the paradigm from opaque distribution contrasts to concept-level white-box adjustments.
\end{abstract}

\begin{links}
    \link{Code}{github.com/ArkciaTheDragon/say-what-you-see}
\end{links}

\section{Introduction}

Vision-language models (VLMs) have achieved strong performance across image captioning, visual question answering, and multimodal reasoning.
However, they remain prone to object hallucination, describing entities that the input image does not contain \citep{rohrbach2018ObjectHallucinationImage, li2023EvaluatingObjectHallucination}.
A substantial body of work mitigates hallucination at decoding time while leaving the model's weights frozen.
Many methods infer visual support through proxy quantities, such as differences between layer distributions \citep{chuang2024DoLaDecodingContrasting, wang2025MLLMCanSee} or between the true image and a deliberately corrupted one \citep{leng2024MitigatingObjectHallucinations,lyu2026InterpretableHallucinationAnalysis}.
Because these corrections are expressed through distribution differences, they do not reveal which visual concept caused a token to change and are difficult to audit when they misfire.
Such proxies can also mislead and require additional model passes.

Sparse autoencoders (SAEs) offer a practical basis for this measurement.
Trained to reconstruct activations under a sparsity constraint, they decompose dense representations into a large dictionary of individually interpretable features \citep{huben2024SparseAutoencodersFind, bricken2023MonosemanticityDecomposingLanguage, templeton2024ScalingMonosemanticityExtracting}, and recent work extends them to vision and multimodal encoders \citep{pach2025SparseAutoencodersLearn, zaigrajew2025InterpretingCLIPHierarchical}.
At the vision-to-language interface, an SAE can convert an image's dense visual activations into a sparse concept inventory.
Naming these features with the VLM places visual evidence and output tokens in a shared semantic vocabulary, allowing direct measurement of support for candidate objects.
Existing SAE-based hallucination methods instead select features through labeled or contrastive supervision and apply them by steering internal activations \citep{hua2025SteeringLVLMsSparse, park2026SparseAutoencoderDrivenVisual, lyu2026InterpretableHallucinationAnalysis}, an intervention that can be difficult to calibrate and audit \citep{braun2025UnderstandingUnReliabilitySteering}.

Building on these observations, we propose \textbf{SaySee}, an interpretable decoding-time method for hallucination reduction that requires no human annotations.
We train an SAE on the frozen VLM's visual activations and name each feature by asking the VLM to describe that feature when amplified in isolation.
At inference, one SAE encoding yields an inventory of supported concepts, which SaySee uses to promote supported object tokens and suppress unsupported ones.
As a lightweight read-only sensor, the SAE leaves the internal computation of the VLM undisturbed and corrects only the output distribution.

We evaluate SaySee on two generative benchmarks using four recent VLMs and seven decoding-time baselines.
SaySee consistently reduces hallucination while improving object recall, establishing a new Pareto frontier with negligible decoding cost and competitive general capability.
Each token promotion can be traced to named features and the image patches that evoked them.

Our contributions are summarized as follows:
\begin{itemize}
\item We propose SaySee, which builds an interpretable cross-modal concept vocabulary from a VLM's visual activations without labeled data and uses it for concept-level output gating.
\item We demonstrate favorable hallucination-coverage trade-offs across four VLMs and two benchmarks, maintaining competitive general capability at minimal cost.
\item We provide concept- and patch-level interpretations for grounded object promotions, exposing the visual features and image patches behind each adjustment.
\end{itemize}

\section{Related Work}

\paragraph{Decoding-time hallucination mitigation.}
Object hallucination, where a model reports entities the image does not contain, is a well-documented failure of large vision-language models \citep{leng2024MitigatingObjectHallucinations}.
A prominent line of work suppresses it at decoding time while leaving the model's weights frozen.
Visual contrastive decoding \citep{leng2024MitigatingObjectHallucinations} contrasts the output distribution with that of a deliberately corrupted image to amplify visually grounded tokens, at the cost of a second forward pass at every step.
DoLa \citep{chuang2024DoLaDecodingContrasting} and DeCo \citep{wang2025MLLMCanSee} correct the final distribution using evidence from earlier layers, a purely LM-side signal that never inspects the image.
OPERA \citep{huang2024OPERAAlleviatingHallucination} penalizes over-trust on a few summary tokens and reallocates attention during beam search.
VISTA \citep{li2025HiddenLifeTokens} steers the last-token representation toward the difference between an image-conditioned and an image-free run, and SHARP \citep{wu2025SHARPSteeringHallucination} edits internal states along directions fitted on contrastive data.

These methods share a shape: they correct hallucination through an opaque quantity, a logit difference, an attention weight, or a steering direction, and none forms an explicit account of what the image actually contains.
Our method differs on exactly this point, measuring coherence in an interpretable feature space and identifying the concept behind each adjustment, which makes it clear why any token was promoted.
Since it requires no contrasts, it stays single-pass, and the sparse autoencoder is a one-time offline probe whose cost never recurs during decoding.

\paragraph{Sparse autoencoders.}
Sparse autoencoders decompose a model's activations into a large dictionary of sparse, monosemantic features and have become a standard instrument for interpreting language models \citep{huben2024SparseAutoencodersFind, bricken2023MonosemanticityDecomposingLanguage, templeton2024ScalingMonosemanticityExtracting}.
Improved architectures such as BatchTopK SAE \citep{bussmann2024BatchTopKSparseAutoencoders} and Matryoshka SAE \citep{bussmann2025LearningMultiLevelFeatures} have made them more powerful, and recent work extends them to vision and multimodal encoders \citep{pach2025SparseAutoencodersLearn, zaigrajew2025InterpretingCLIPHierarchical}.
Predominantly, SAEs serve as a microscope that reads what a model represents.
Steering with SAEs, however, can be brittle and difficult to calibrate \citep{braun2025UnderstandingUnReliabilitySteering, wu2025AxBenchSteeringLLMs}.
Many SAE latents are neither reliably interpretable nor reliably steerable, and any injection alters the model's internal computation in ways that are hard to audit.
Our method preserves the interpretive advantage of the SAE and never writes to the intermediate states of the model, a distinction from existing SAE-based methods that we make precise below.

\begin{table}[t]
\centering
\begingroup\small
\begin{tabular}{lcccc}
\toprule
Method & SAE & Compatible & Single-pass & Label-free \\
\midrule
OPERA & $\times$ & $\times$   & $\times$   & \checkmark \\
VCD   & $\times$ & \checkmark & $\times$   & \checkmark \\
SHARP & $\times$ & \checkmark & \checkmark & $\times$   \\
VISTA & $\times$ & \checkmark & \checkmark & \checkmark \\
DoLa  & $\times$ & \checkmark & \checkmark & \checkmark \\
DeCo  & $\times$ & \checkmark & \checkmark & \checkmark \\
\midrule
SSL   & \checkmark & $\times$   & \checkmark & $\times$   \\
CNS   & \checkmark & \checkmark & $\times$   & \checkmark \\
SAVE  & \checkmark & \checkmark & \checkmark & $\times$   \\
\midrule
\textbf{Ours} & \checkmark & \checkmark & \checkmark & \checkmark \\
\bottomrule
\end{tabular}
\endgroup
\caption{Decoding-time hallucination mitigation for frozen VLMs.
\emph{Compatible} marks methods that apply to every evaluated backbone without architectural modification.
Our method is the first SAE-interpretable, label-free and single-pass method that applies to all models.}
\label{tab:landscape}
\end{table}

\paragraph{SAEs in VLM hallucination mitigation.}
\cref{tab:landscape} summarizes decoding-time mitigation for frozen VLMs by whether a method uses a sparse autoencoder, applies to every evaluated model, needs labeled data, and adds forward cost.
Closest to us, SAE-based methods carry an interpretable basis but set the interpretation aside.
They pick features through labeled or contrastive supervision and apply them by steering internal activations, as in SSL \citep{hua2025SteeringLVLMsSparse}, SAVE \citep{park2026SparseAutoencoderDrivenVisual}, and CNS \citep{lyu2026InterpretableHallucinationAnalysis}.
We use the image's feature activations as a semantic sensor of what it contains and reshape the logits to agree with it, so every decode-time adjustment traces to a named, image-grounded concept.
This preserves legibility, needs no labeled data, keeps decoding single-pass, and applies to every evaluated model.
Details of these methods appear in the appendix.

\section{Method}

\begin{figure*}[t]
\centering
\includegraphics[width=0.9\textwidth]{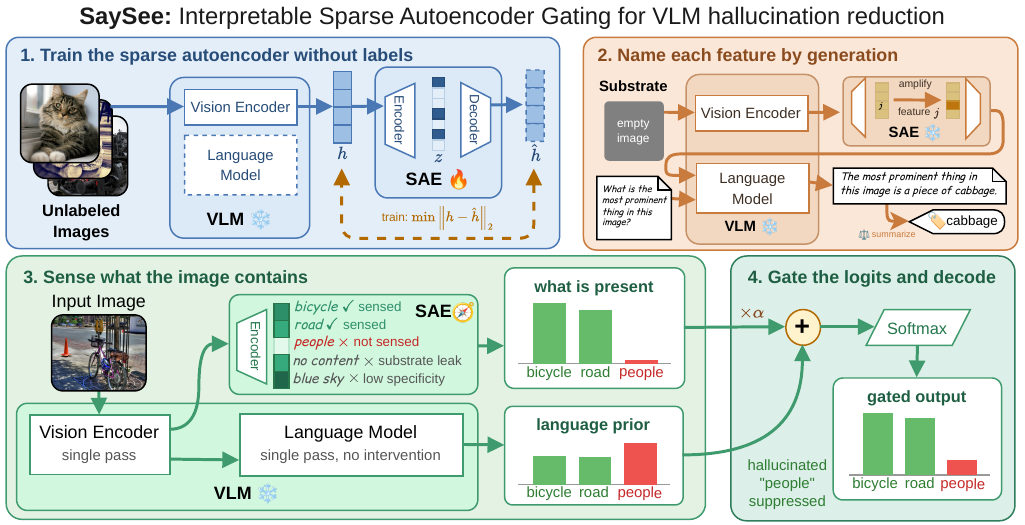}
\caption{
Overview of SaySee.
A sparse autoencoder trained on a frozen VLM's visual activations yields an interpretable concept vocabulary, which reads the image once and gates decoding toward the tokens whose concepts the image supports.
}
\label{fig:overview}
\end{figure*}

Our method builds an interpretable, cross-modal concept vocabulary from the frozen VLM's own features, and then uses it to bias decoding toward tokens the image supports.
The vocabulary is produced once, offline, by a self-supervised sparse autoencoder and a label-free cleaning pipeline, and is then reused across all prompts at no per-task cost.
At inference we update no VLM weights, run no second forward pass, and use no labeled data.

\subsection{Building the Coherence Sensor}

\paragraph{A cross-modal feature dictionary.}
A sparse autoencoder consists of its encoder and its decoder.
The encoder $f_{\mathrm{enc}} : \mathbb{R}^{d} \to \mathbb{R}^{m}$ maps an activation to a code $f_{\mathrm{enc}}(h) = \psi(h W_{\mathrm{enc}} + b_{\mathrm{enc}})$, where $\psi$ is a sparsifying function, and the decoder $f_{\mathrm{dec}} : \mathbb{R}^{m} \to \mathbb{R}^{d}$ reconstructs the activation from that code as $f_{\mathrm{dec}}(z) = z W_{\mathrm{dec}} + b_{\mathrm{dec}}$, whose rows are the $m$ dictionary features.
We train the SAEs on the vision activations $h \in \mathbb{R}^{d}$ that the frozen VLM produces for a corpus of unlabeled images, read at the vision-to-language projection where visual patches enter the language model.
Writing the code as $z = f_{\mathrm{enc}}(h) \in \mathbb{R}^{m}$, with sparsity enforced by $\psi$, training minimizes the reconstruction error
\begin{equation}
\mathcal{L} = \mathbb{E}_{h} \left[ \left\lVert h - f_{\mathrm{dec}}(f_{\mathrm{enc}}(h)) \right\rVert_2^2 \right].
\end{equation}
Training is self-supervised on activations alone, with no image labels, and yields a typically overcomplete dictionary of $m$ features whose codes are sparse and non-negative.
Because these features live where vision meets language, they form a shared vocabulary in which image content and output tokens can be compared.

\paragraph{Naming features without supervision.}
To use a feature as vocabulary, we label it by generation-as-interpretation.
We inject each feature in isolation into ``empty'' images such as uniform gray images, which we refer to as \textit{substrates}.
The injection intercepts the projector output $h$ at the vision-to-language interface, encodes it into the SAE code $z = f_{\mathrm{enc}}(h)$, overwrites the target feature $j$ with a large amplitude $a$, such as $a = 100$, and decodes the edited code back in place of the original activation,
\begin{equation}
\tilde h = f_{\mathrm{dec}}\!\left( z \; \text{with} \; z_j \leftarrow a \right).
\end{equation}
Then we let the VLM describe what it sees in the injected activations $\{\tilde h\}$, and use an LM judge to summarize these self-explanations into a short concept label $y$.
The judge can be the VLM itself, synthesizing only its own descriptions of self-supervised features, with no access to any visual context, thereby ensuring that no human annotations or image labels are introduced into the process.
Tokenizing the label $y_j$ against the VLM vocabulary $\mathcal{V}$ gives a token-id set $T_j \subseteq \mathcal{V}$ for each feature $j$.

\paragraph{Cleaning a noisy vocabulary.}
Automatic interpretation of this kind is inherently noisy, and two failure modes degrade the raw vocabulary.
First, not every SAE feature necessarily encodes a semantic concept \citep{liu2026WhatDoesSparse}.
We observe that some generated descriptions are dominated by the substrate used to carry the amplified feature, with labels such as \emph{gray field} or \emph{visual noise} that convey no meaningful image content, indicating that the feature did not elicit a coherent concept from the model.
As keeping such features injects spurious tokens into the vocabulary, we down-weight them with a substrate-clean weight $c_j$.
We embed feature $j$'s concept label $y_j$ with a fixed sentence embedder $e$ and measure its closest match to a fixed set of substrate descriptions $S$, then pass that similarity through an affine logistic sigmoid $\sigma$,
\begin{equation}
c_j = \sigma\!\left( -\max_{s \in S} \cos\big(e(y_j),\, e(s)\big) \right) \in (0, 1),
\end{equation}
so that a label distinct from every substrate description keeps $c_j$ near $1$ while a substrate-like label is driven toward $0$.

Second,
it has been observed that some features activate densely across inputs \citep{sun2025DenseSAELatents}, and the more frequently a feature fires across images, the less its activation reveals about what any particular image contains.
We therefore measure each feature's fire rate $\rho_j \in [0, 1]$, the fraction of the unlabeled corpus on which it activates, so that its specificity $1 - \rho_j$ stays high for image-specific features and fades toward zero for universal ones.

We fold them into a single per-feature reliability weight
\begin{equation} \label{eq:reliability-weight}
w_j = c_j \, (1 - \rho_j) ,
\end{equation}
which we carry into gating.
A feature informs the coherence signal in proportion to how far its label sits from the substrate set and how selectively it fires, so unreliable features fade out smoothly.
Details regarding the cleaning process, including the summarization judge prompt, are provided in the appendix.

\subsection{Decoding-Time Coherence Gating}

Given the cleaned, weighted vocabulary, gating scores each candidate output token by how well the image supports its meaning.
For an input image $x$, the frozen VLM emits $P$ visual token representations $h_1, \dots, h_P$, the SAE encodes each into a sparse code $z_p = f_{\mathrm{enc}}(h_p)$, and we max-pool across patches to obtain the image feature inventory
\begin{equation}
\Phi \in \mathbb{R}^{m}, \qquad \Phi_j = \max_{1 \le p \le P} z_{p,j} ,
\end{equation}
where $\Phi_j$ is large when feature $j$ is present in the image.
Using the reliability weight from \cref{eq:reliability-weight} and token sets from the sensor, we form the sparse affinity matrix $A \in \mathbb{R}^{|\mathcal{V}| \times m}$,
\begin{equation}
A_{v,j} =
\begin{cases}
w_j / |T_j| & v \in T_j \\
0 & \text{otherwise},
\end{cases}
\end{equation}
which links each output token $v$ to the image features whose concept it names, weighted by reliability and divided by label length so multi-token labels do not accumulate disproportionate mass.
The coherence of token $v$ with the image is then
\begin{equation}
s_v = (A\Phi)_v = \sum_{j :\, v \in T_j} \frac{w_j}{|T_j|}\, \Phi_j ,
\end{equation}
which is large when $v$ names a concept whose reliable feature fires strongly on this image.
We rescale by the peak value, $\hat{s}_v = s_v / \max_{u} s_u \in [0, 1]$, ensuring the bias remains on a fixed scale across images.
At decoding step $t$ with raw logits $\ell_t \in \mathbb{R}^{|\mathcal{V}|}$, we emit the gated logits
\begin{equation}
\tilde{\ell}_t = \ell_t + \alpha \, \hat{s} ,
\end{equation}
where $\alpha > 0$ is the gating strength.
While the step-dependent base logits $\ell_t$ supply prompt and prefix context, $\hat{s}$ depends only on the image and is computed once per generation, adding a single vector per token with no extra forward pass.

The gating signal is deliberately one-sided, because the sensor measures presence with far more confidence than absence.
A firing feature is positive evidence that its concept appears in the image, whereas a silent feature is more ambiguous, since the concept may be small, occluded, or missed by an imperfect dictionary.
Boosting tokens based on a reliable presence signal therefore rests on firmer ground than penalizing them based on an unreliable absence signal, and helps preserve the recall of objects.
Because the biased logits pass through a softmax, lifting a grounded token lowers the relative probability of every competitor, therefore a hallucinated token is demoted automatically.

\section{Experiments}

\begin{table*}[t]
\centering
\begingroup\small
\begin{tabular}{l S[table-format=2.2,table-number-alignment=center,detect-weight=true,detect-mode=true,table-align-text-post=false,table-space-text-post={\textsubscript{\textpm0.00}}] S[table-format=2.2,table-number-alignment=center,detect-weight=true,detect-mode=true,table-align-text-post=false,table-space-text-post={\textsubscript{\textpm0.00}}] S[table-format=2.2,table-number-alignment=center,detect-weight=true,detect-mode=true,table-align-text-post=false,table-space-text-post={\textsubscript{\textpm0.00}}] S[table-format=2.2,table-number-alignment=center,detect-weight=true,detect-mode=true,table-align-text-post=false,table-space-text-post={\textsubscript{\textpm0.00}}] S[table-format=2.2,table-number-alignment=center,detect-weight=true,detect-mode=true,table-align-text-post=false,table-space-text-post={\textsubscript{\textpm0.00}}] S[table-format=2.2,table-number-alignment=center,detect-weight=true,detect-mode=true,table-align-text-post=false,table-space-text-post={\textsubscript{\textpm0.00}}] S[table-format=2.2,table-number-alignment=center,detect-weight=true,detect-mode=true,table-align-text-post=false,table-space-text-post={\textsubscript{\textpm0.00}}] S[table-format=2.2,table-number-alignment=center,detect-weight=true,detect-mode=true,table-align-text-post=false,table-space-text-post={\textsubscript{\textpm0.00}}]}
\toprule
Method & \multicolumn{2}{c}{LLaVA-NeXT-Vicuna-7B} & \multicolumn{2}{c}{Gemma-4-E4B-it} & \multicolumn{2}{c}{Qwen3.5-4B} & \multicolumn{2}{c}{InternVL3.5-8B} \\
\cmidrule(lr){2-3} \cmidrule(lr){4-5} \cmidrule(lr){6-7} \cmidrule(lr){8-9}
 & {CHAIR $\downarrow$} & {Recall $\uparrow$} & {CHAIR $\downarrow$} & {Recall $\uparrow$} & {CHAIR $\downarrow$} & {Recall $\uparrow$} & {CHAIR $\downarrow$} & {Recall $\uparrow$} \\
\midrule
Vanilla & 9.84{\textsubscript{\textpm0.81}} & 62.32{\textsubscript{\textpm1.20}} & 8.80{\textsubscript{\textpm0.71}} & 63.64{\textsubscript{\textpm1.25}} & 11.52{\textsubscript{\textpm0.85}} & 72.90{\textsubscript{\textpm1.19}} & 10.54{\textsubscript{\textpm0.75}} & 67.49{\textsubscript{\textpm1.15}} \\
\midrule
VCD & 8.99{\textsubscript{\textpm0.74}} & 64.08{\textsubscript{\textpm1.27}} & \color{gray}9.41{\textsubscript{\textpm0.68}} & 64.84{\textsubscript{\textpm1.25}} & \color{gray}11.61{\textsubscript{\textpm1.01}} & 74.48{\textsubscript{\textpm1.12}} & \color{gray}10.78{\textsubscript{\textpm0.77}} & 68.24{\textsubscript{\textpm1.12}} \\
OPERA & 8.97{\textsubscript{\textpm2.86}} & \color{gray}53.94{\textsubscript{\textpm1.39}} & 8.52{\textsubscript{\textpm0.61}} & 64.21{\textsubscript{\textpm1.27}} & {\color{gray}N/A} & {\color{gray}N/A} & 9.48{\textsubscript{\textpm0.99}} & \color{gray}65.85{\textsubscript{\textpm1.24}} \\
DoLa & \color{gray}13.99{\textsubscript{\textpm0.80}} & \multicolumn{1}{c}{\underline{64.65{\textsubscript{\textpm1.20}}}} & \color{gray}8.82{\textsubscript{\textpm0.66}} & 64.71{\textsubscript{\textpm1.17}} & \color{gray}14.60{\textsubscript{\textpm0.74}} & 73.85{\textsubscript{\textpm1.17}} & \color{gray}12.13{\textsubscript{\textpm0.80}} & \color{gray}66.04{\textsubscript{\textpm1.19}} \\
DeCo & 7.84{\textsubscript{\textpm0.76}} & \color{gray}62.13{\textsubscript{\textpm1.23}} & 8.63{\textsubscript{\textpm0.64}} & 65.34{\textsubscript{\textpm1.20}} & \multicolumn{1}{c}{\underline{11.42{\textsubscript{\textpm0.71}}}} & 74.54{\textsubscript{\textpm1.09}} & 10.25{\textsubscript{\textpm0.72}} & \multicolumn{1}{c}{\underline{68.56{\textsubscript{\textpm1.17}}}} \\
SSL & \multicolumn{1}{c}{\phantom{0}\underline{5.93{\textsubscript{\textpm0.71}}}} & \color{gray}61.06{\textsubscript{\textpm1.20}} & {\color{gray}N/A} & {\color{gray}N/A} & {\color{gray}N/A} & {\color{gray}N/A} & 8.93{\textsubscript{\textpm0.72}} & \color{gray}62.76{\textsubscript{\textpm1.25}} \\
CNS & 8.78{\textsubscript{\textpm0.75}} & 63.77{\textsubscript{\textpm1.19}} & 8.76{\textsubscript{\textpm0.62}} & \multicolumn{1}{c}{\underline{65.53{\textsubscript{\textpm1.22}}}} & 11.43{\textsubscript{\textpm0.80}} & \bfseries 75.24{\textsubscript{\textpm1.14}} & 10.49{\textsubscript{\textpm0.73}} & 67.49{\textsubscript{\textpm1.16}} \\
VISTA & 8.42{\textsubscript{\textpm1.34}} & \color{gray}61.69{\textsubscript{\textpm1.21}} & \multicolumn{1}{c}{\phantom{0}\underline{8.23{\textsubscript{\textpm0.65}}}} & \color{gray}63.07{\textsubscript{\textpm1.14}} & \color{gray}11.67{\textsubscript{\textpm0.72}} & 73.85{\textsubscript{\textpm1.18}} & \multicolumn{1}{c}{\phantom{0}\underline{8.37{\textsubscript{\textpm2.90}}}} & \color{gray}62.00{\textsubscript{\textpm1.43}} \\
\midrule
SaySee (ours) & \bfseries 5.55{\textsubscript{\textpm1.17}} & \bfseries 65.85{\textsubscript{\textpm1.22}} & \bfseries 5.11{\textsubscript{\textpm1.65}} & \bfseries 66.41{\textsubscript{\textpm1.21}} & \bfseries 10.80{\textsubscript{\textpm0.67}} & \multicolumn{1}{c}{\underline{74.80{\textsubscript{\textpm1.12}}}} & \bfseries 5.91{\textsubscript{\textpm2.03}} & \bfseries 69.38{\textsubscript{\textpm1.12}} \\
\bottomrule
\end{tabular}

\endgroup
\caption{
COCO-caption CHAIR.
Values are means with bootstrap standard errors over evaluation items.
The best entry per column is bold and the second best is underlined, while entries worse than the vanilla model are grayed.
Every baseline is shown at its oracle-selected operating point and SaySee at the strength chosen by the unsupervised length criterion.
}
\label{tab:coco-main}
\end{table*}

\begin{table*}[t]
\centering
\begingroup\small
\begin{tabular}{l S[table-format=2.2,table-number-alignment=center,detect-weight=true,detect-mode=true,table-align-text-post=false,table-space-text-post={\textsubscript{\textpm0.00}}] S[table-format=2.2,table-number-alignment=center,detect-weight=true,detect-mode=true,table-align-text-post=false,table-space-text-post={\textsubscript{\textpm0.00}}] S[table-format=2.2,table-number-alignment=center,detect-weight=true,detect-mode=true,table-align-text-post=false,table-space-text-post={\textsubscript{\textpm0.00}}] S[table-format=2.2,table-number-alignment=center,detect-weight=true,detect-mode=true,table-align-text-post=false,table-space-text-post={\textsubscript{\textpm0.00}}] S[table-format=2.2,table-number-alignment=center,detect-weight=true,detect-mode=true,table-align-text-post=false,table-space-text-post={\textsubscript{\textpm0.00}}] S[table-format=2.2,table-number-alignment=center,detect-weight=true,detect-mode=true,table-align-text-post=false,table-space-text-post={\textsubscript{\textpm0.00}}] S[table-format=2.2,table-number-alignment=center,detect-weight=true,detect-mode=true,table-align-text-post=false,table-space-text-post={\textsubscript{\textpm0.00}}] S[table-format=2.2,table-number-alignment=center,detect-weight=true,detect-mode=true,table-align-text-post=false,table-space-text-post={\textsubscript{\textpm0.00}}]}
\toprule
Method & \multicolumn{2}{c}{LLaVA-NeXT-Vicuna-7B} & \multicolumn{2}{c}{Gemma-4-E4B-it} & \multicolumn{2}{c}{Qwen3.5-4B} & \multicolumn{2}{c}{InternVL3.5-8B} \\
\cmidrule(lr){2-3} \cmidrule(lr){4-5} \cmidrule(lr){6-7} \cmidrule(lr){8-9}
 & {CHAIR $\downarrow$} & {Cover $\uparrow$} & {CHAIR $\downarrow$} & {Cover $\uparrow$} & {CHAIR $\downarrow$} & {Cover $\uparrow$} & {CHAIR $\downarrow$} & {Cover $\uparrow$} \\
\midrule
Vanilla & 7.26{\textsubscript{\textpm0.47}} & 63.16{\textsubscript{\textpm0.62}} & 5.32{\textsubscript{\textpm0.24}} & 69.66{\textsubscript{\textpm0.63}} & 8.61{\textsubscript{\textpm0.29}} & 75.34{\textsubscript{\textpm0.60}} & 4.57{\textsubscript{\textpm0.29}} & 63.11{\textsubscript{\textpm0.64}} \\
\midrule
VCD & \color{gray}7.90{\textsubscript{\textpm0.32}} & \multicolumn{1}{c}{\underline{65.16{\textsubscript{\textpm0.61}}}} & \color{gray}5.62{\textsubscript{\textpm0.24}} & 70.46{\textsubscript{\textpm0.64}} & \color{gray}9.15{\textsubscript{\textpm0.28}} & \multicolumn{1}{c}{\underline{76.11{\textsubscript{\textpm0.58}}}} & \color{gray}4.89{\textsubscript{\textpm0.31}} & \color{gray}62.84{\textsubscript{\textpm0.61}} \\
OPERA & \color{gray}8.15{\textsubscript{\textpm1.78}} & \color{gray}52.32{\textsubscript{\textpm0.85}} & \color{gray}5.42{\textsubscript{\textpm0.25}} & 70.41{\textsubscript{\textpm0.63}} & {\color{gray}N/A} & {\color{gray}N/A} & \color{gray}8.33{\textsubscript{\textpm0.49}} & \color{gray}54.05{\textsubscript{\textpm0.73}} \\
DoLa & \color{gray}10.71{\textsubscript{\textpm0.37}} & 64.89{\textsubscript{\textpm0.65}} & \color{gray}6.42{\textsubscript{\textpm0.28}} & 70.32{\textsubscript{\textpm0.65}} & \color{gray}10.93{\textsubscript{\textpm0.31}} & 75.70{\textsubscript{\textpm0.58}} & \color{gray}5.42{\textsubscript{\textpm0.31}} & 64.43{\textsubscript{\textpm0.62}} \\
DeCo & \bfseries 5.57{\textsubscript{\textpm0.32}} & 64.46{\textsubscript{\textpm0.64}} & \multicolumn{1}{c}{\phantom{0}\underline{5.13{\textsubscript{\textpm0.25}}}} & 70.11{\textsubscript{\textpm0.63}} & \multicolumn{1}{c}{\phantom{0}\underline{8.13{\textsubscript{\textpm0.27}}}} & \color{gray}75.30{\textsubscript{\textpm0.60}} & 4.54{\textsubscript{\textpm0.28}} & 64.46{\textsubscript{\textpm0.61}} \\
SSL & \multicolumn{1}{c}{\phantom{0}\underline{5.85{\textsubscript{\textpm0.29}}}} & \color{gray}61.61{\textsubscript{\textpm0.61}} & {\color{gray}N/A} & {\color{gray}N/A} & {\color{gray}N/A} & {\color{gray}N/A} & \multicolumn{1}{c}{\phantom{0}\underline{4.22{\textsubscript{\textpm0.30}}}} & \color{gray}62.91{\textsubscript{\textpm0.62}} \\
CNS & 7.06{\textsubscript{\textpm0.30}} & 64.48{\textsubscript{\textpm0.62}} & \color{gray}5.53{\textsubscript{\textpm0.26}} & 69.96{\textsubscript{\textpm0.64}} & \color{gray}9.20{\textsubscript{\textpm0.29}} & \bfseries 76.57{\textsubscript{\textpm0.56}} & \color{gray}4.77{\textsubscript{\textpm0.31}} & 63.11{\textsubscript{\textpm0.63}} \\
VISTA & 6.77{\textsubscript{\textpm0.38}} & \color{gray}62.57{\textsubscript{\textpm0.64}} & \color{gray}5.83{\textsubscript{\textpm0.26}} & \multicolumn{1}{c}{\underline{70.66{\textsubscript{\textpm0.65}}}} & 8.59{\textsubscript{\textpm0.28}} & 75.34{\textsubscript{\textpm0.58}} & \color{gray}4.85{\textsubscript{\textpm0.37}} & \bfseries 65.14{\textsubscript{\textpm0.66}} \\
\midrule
SaySee (ours) & 6.16{\textsubscript{\textpm0.42}} & \bfseries 67.77{\textsubscript{\textpm0.62}} & \bfseries 3.02{\textsubscript{\textpm0.50}} & \bfseries 71.57{\textsubscript{\textpm0.64}} & \bfseries 5.59{\textsubscript{\textpm0.79}} & 75.39{\textsubscript{\textpm0.58}} & \bfseries 1.43{\textsubscript{\textpm0.68}} & \multicolumn{1}{c}{\underline{64.87{\textsubscript{\textpm0.66}}}} \\
\bottomrule
\end{tabular}

\endgroup
\caption{
AMBER-generative.
Formatting follows \cref{tab:coco-main}.
}
\label{tab:amber-main}
\end{table*}

\begin{figure*}[t]
\centering
\includegraphics[width=0.98\textwidth]{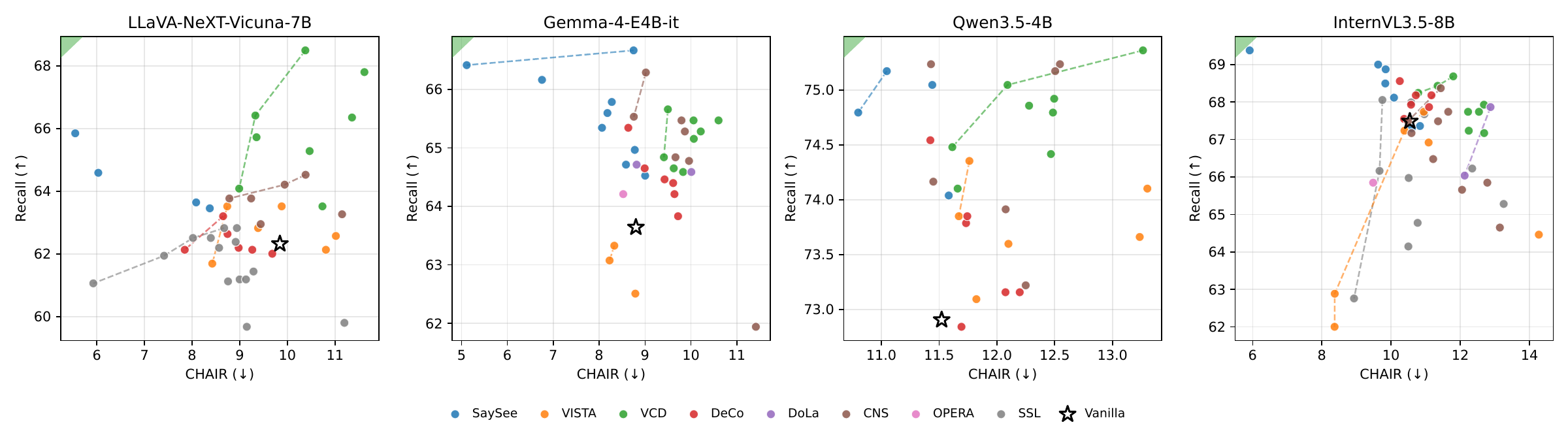}
\caption{
Hallucination against object recall on COCO-caption CHAIR, with the swept configurations of every method plotted as points.
The upper left is better.
For legibility the axes are cropped to a one-sided Tukey fence at $1.5$ times the interquartile range, computed per panel over all methods jointly, so only the poor tail of each axis is affected.
The crop omits $35$ degenerate configurations from the total of $200$, and the uncropped figure is provided in the appendix.
}
\label{fig:coco-pareto}
\end{figure*}

\begin{figure}[t]
\centering
\includegraphics[width=0.9\columnwidth]{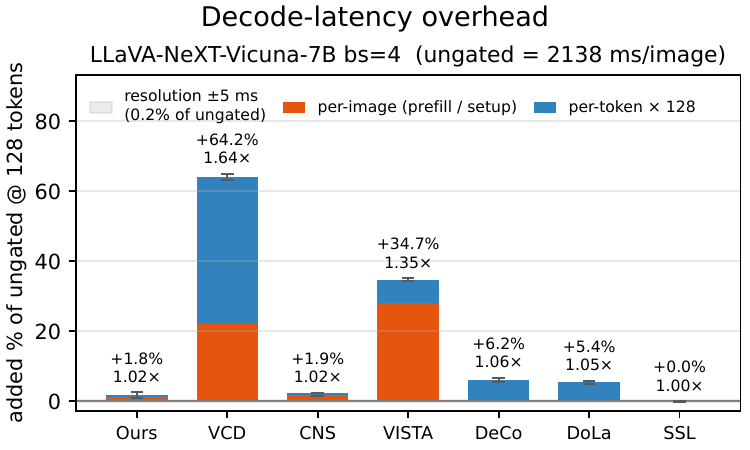}
\caption{
Decoding cost with LLaVA-NeXT-Vicuna-7B.
Gating adds a small constant for the single sensor read while a contrastive baseline pays on every token.
}
\label{fig:latency-overhead}
\end{figure}

\subsection{Setup}

\paragraph{Models and benchmarks.}
We evaluate on four recent open vision-language models that differ in scale and in how visual tokens enter the language model: LLaVA-NeXT-Vicuna-7B \citep{liu2024llavanext}, Gemma-4-E4B-it \citep{team2026Gemma4Technical}, Qwen3.5-4B \citep{qwen3.5}, and InternVL3.5-8B \citep{wang2025InternVL35AdvancingOpenSource}.
No weight of any model is updated at any point in the pipeline.

Our main results are on two open-ended generation benchmarks, where hallucination is measured in free-form descriptions.
Because a method can lower the hallucination metric by describing less, a hallucination number is only interpretable next to a coverage number.
On COCO-caption CHAIR \citep{rohrbach2018ObjectHallucinationImage} we report CHAIR, the fraction of mentioned objects absent from the annotation, along with object Recall.
On AMBER-generative \citep{wang2024AMBERLLMfreeMultidimensional} we report the instance-level CHAIR along with Cover.
In addition, we measure general capability separately on LLaVA-Bench in-the-Wild \citep{liu2023VisualInstructionTuning}.
The models we evaluate have largely saturated the classification benchmark POPE \citep{li2023EvaluatingObjectHallucination}, where our preliminary explorations with the baselines found only marginal gains and minimal differences.
We therefore report POPE, along with the remaining metrics of the two generative benchmarks, in the appendix, where the conclusions agree with the ones drawn here.
Evaluations are conducted through LMMs-Eval \citep{zhang2025LMMsEvalRealityCheck} for standardized, reproducible benchmarking.

\paragraph{Baselines.}
We compare against seven decoding-time methods that require no weight update, spanning three families of correction signal: layer contrast in DoLa \citep{chuang2024DoLaDecodingContrasting} and DeCo \citep{wang2025MLLMCanSee}, image contrast in VCD \citep{leng2024MitigatingObjectHallucinations} and CNS \citep{lyu2026InterpretableHallucinationAnalysis}, and intervention on internal states in OPERA \citep{huang2024OPERAAlleviatingHallucination}, VISTA \citep{li2025HiddenLifeTokens}, and SSL \citep{hua2025SteeringLVLMsSparse}.
Two do not reach all four backbones, as OPERA's retrospection requires rewinding a decoding state that Qwen3.5's linear attention does not expose, and SSL reuses a fixed pair of externally released SAE directions whose residual width matches only two of our models.
We mark those cells N/A and give full details in the appendix.

Unless a method's design explicitly forbids it, all generation is greedy with a single beam, making the results deterministic.
The reported variation reflects the bootstrap standard error provided by LMMs-Eval.

\paragraph{Sensor preparation.}
For each vision backbone we train one BatchTopK SAE \citep{bussmann2024BatchTopKSparseAutoencoders} on the activations at its vision-to-language interface, using SAELens \citep{bloom2024saetrainingcodebase}.
The expansion rates are set to $1\times$ or $2\times$ for an explained variance of around $90\%$, and the sparsity ranges over $\{10, 50, 100\}$ active features per token, depending on how aggressively the backbone pools its patches.
All four are trained on the same fixed budget of $260$M activation tokens, drawn from the $118$K COCO train2017 images.
Only the images enter the pipeline, and no annotation of any kind is read at any stage.
Training converges at roughly a third of the schedule on every SAE, and no early stopping or per-model schedule is tuned.
Each SAE only adds between $0.16\%$ and $0.79\%$ of its VLM's parameter count.

Building a sensor takes between $39$ minutes and $4$ hours of training and between $38$ minutes and $10$ hours of interpretation, for a total of roughly one day of GPU hours across all four models on a single NVIDIA RTX A6000.
This cost is paid once per backbone and is then reused for every prompt and every benchmark, whereas the contrastive baselines pay their cost repeatedly on every decoded token.

\paragraph{Evaluation protocol.}
To emphasize the label-free nature, we adopt a protocol that deliberately disadvantages our own method.
SaySee exposes one hyperparameter, the gating strength $\alpha$, and we select it by a label-free criterion that does not consult a metric.
We rerun this selection separately for each model and each benchmark, drawing $32$ unlabeled images from that benchmark, increasing $\alpha$, and retaining the largest value whose mean description length remains within $+15\%$ of that of the vanilla model.
This also closes the channel through which a sufficiently strong gate would cause the model to loop over grounded objects and artificially lower the CHAIR metric.

Every baseline, in contrast, is granted an oracle.
Reproducing each method's tuning procedure on four new models is beyond our budget, so we instead sweep its recommended hyperparameter range and report, per model and per benchmark, the label-optimal point under a fixed preference-weighted Pareto criterion.
Baselines are therefore shown at the best trade-off they can achieve with knowledge of the answers, while our method is shown at an unsupervised choice, which makes our lead in \cref{tab:coco-main,tab:amber-main} conservative.

\subsection{Main Results}

On COCO-caption CHAIR, SaySee attains the lowest hallucination rate on all models, reducing it by $42\%$ on Gemma and $44\%$ on both LLaVA and InternVL compared to the vanilla model, while simultaneously improving object recall on all models.
On AMBER-generative, it achieves the lowest rate in three of four cases, reaching a $69\%$ reduction on InternVL and $43\%$ on Gemma, while also attaining the highest coverage in two cases.
At the single cell where DeCo reaches $5.57$ compared to our $6.16$, DeCo's coverage is $3.3$ points below ours.

Across the eight model-benchmark combinations, SaySee is the only method that never degrades either axis relative to the vanilla model.
OPERA loses between $8$ and $11$ points of coverage on LLaVA-NeXT on both benchmarks and on InternVL on AMBER-generative, SSL achieves its low LLaVA hallucination rate with coverage below the vanilla model on both benchmarks, and VCD, DoLa, CNS, and VISTA each raise the hallucination rate above the vanilla model on at least one model.
While DeCo does not raise the hallucination rate, its coverage falls slightly below the vanilla model for LLaVA-NeXT on COCO and Qwen3.5 on AMBER-generative.
Regressions of this kind have been reported in prior work, which makes the joint improvement noteworthy.
Additionally, the sensors are trained only on COCO images, so AMBER-generative evaluates them on a different image distribution, and the gains persisting there indicate that SaySee's concept vocabulary captures transferable visual-semantic structure.

A single operating point does not adequately characterize the trade-off between hallucination reduction and recall, so \cref{fig:coco-pareto} plots the swept configurations of every method as points in the hallucination-recall plane.
SaySee reaches points in the upper-left that lie outside the swept region of every baseline, placing it on the Pareto frontier of every model.
The figure also makes the shape of the baselines' behavior visible.
Their sweeps move roughly along a line of constant trade-off, reducing hallucination by describing less, whereas ours deviates from that line with greater attention to both objectives.
The AMBER frontier and uncropped versions of both appear in the appendix.

\subsection{Inference Cost and General Capability}

SaySee computes $\hat s$ once per image and then adds a single vector to the logits at each step, so its marginal cost per token should be minimal.
\cref{fig:latency-overhead} confirms this by fitting time per image against forced generation length, which separates the fixed per-image cost from the per-step cost.
Gating is indistinguishable from the vanilla model per token, and the sensor read leaves a whole caption only $1.8\%$ more expensive, making SaySee the second-fastest overall, behind only the non-transferable SSL.

\begin{table}[t]
\centering
\begingroup\small
\begin{tabular}{lccccc}
\toprule
 & {Vanilla} & \multicolumn{2}{c}{Unsupervised $\alpha$} & \multicolumn{2}{c}{Best $\alpha$} \\
\cmidrule(lr){3-4} \cmidrule(lr){5-6}
Model & {Score} & {$\alpha$} & {Score} & {$\alpha$} & {Score} \\
\midrule
LLaVA & 65.8 & 3 & 62.8 & 1 & 68.5 \\
Gemma & 84.9 & 8 & 79.7 & 1 & 84.5 \\
Qwen & 109.5 & 5 & 107.0 & 4 & 110.7 \\
InternVL & 77.6 & 5 & 77.5 & 2 & 78.6 \\
\bottomrule
\end{tabular}

\endgroup
\caption{
General capability on LLaVA-Bench in-the-Wild, scored by a GPT judge against a reference answer.
$\alpha$ is selected on this task by the same unsupervised length criterion.
}
\label{tab:llava-bench}
\end{table}

A decode-time bias that reduced hallucination by making the model terser or blander would be of limited use.
Because appropriate gating strength is task-dependent, we reselect $\alpha$ on LLaVA-Bench in-the-Wild with the same length criterion and report both that choice and the sweep peak.
The length-selected strength stays within $0.1$ points of vanilla on InternVL with a modest $2.5$ to $5.2$ point trade-off on the rest, reflecting a captioning heuristic transferred to open-ended QA.
With a milder strength, three backbones score above the vanilla model and the fourth stays within $0.4$ points, showing calibrated gating maintains general capability.

\begin{figure}[t]
\centering
\includegraphics[width=\columnwidth]{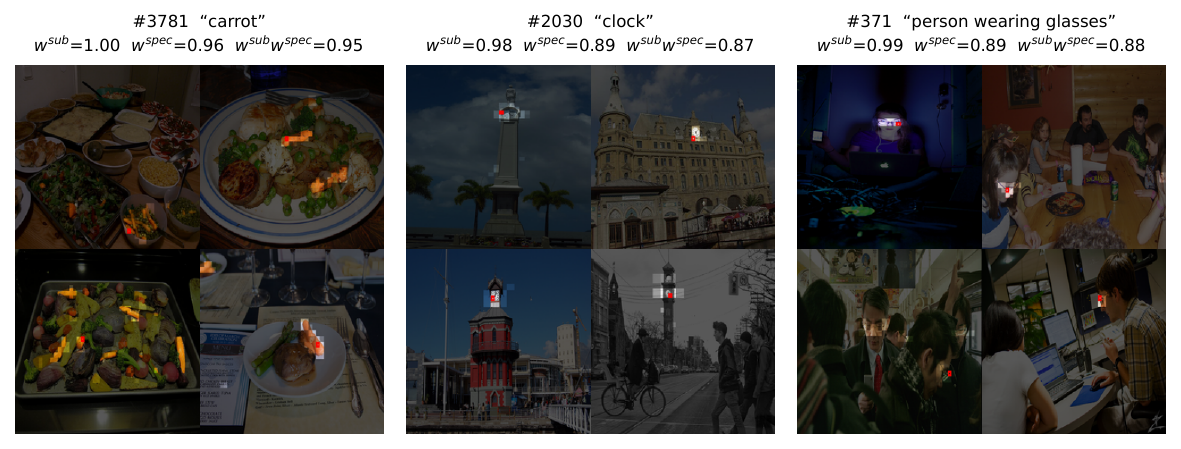}
\caption{
Three features of the LLaVA sensor, each shown with its top-activating COCO images and the patches it responds to, with the strongest patch ringed.
All three carry coherent concepts and keep a high reliability weight.
}
\label{fig:case-features}
\end{figure}

\begin{figure}[t]
\centering
\includegraphics[width=.9\columnwidth]{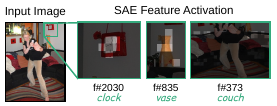}
\includegraphics[width=.52\columnwidth]{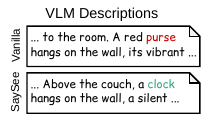}%
\hfill
\includegraphics[width=.47\columnwidth]{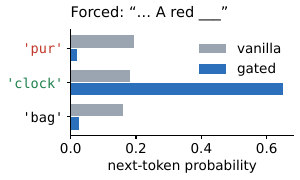}
\caption{
A single corrected decoding step on a COCO-caption CHAIR image, showing the image and the patches on which feature 2030, labeled \emph{clock}, fires, and the change in next-token probability that gating applies to the leading candidate tokens, following the teacher-forced prefix from the vanilla model, \emph{``\dots a touch of nature to the room. A red''}.
}
\label{fig:case-403}
\end{figure}
\subsection{What the Gate Sees and Says}

What distinguishes SaySee from every baseline is that its correction can be traced and interpreted directly from the image.
\cref{fig:case-features} shows examples of the vocabulary SaySee learned, which contains highly specific and spatially localized concepts such as \emph{person wearing glasses}.
The appendix provides additional examples, along with the failure modes that the reliability weight successfully filters out.

\cref{fig:case-403} shows SaySee in operation during decoding.
Describing a living room, the vanilla model has written \emph{``\dots adding a touch of nature to the room. A red''} and its most probable continuation begins the word \emph{purse}, an object the image does not support.
The sensor fires $284$ active features on this image, among them feature $2030$, whose concept label is \emph{clock}, firing on the object that was mistaken by the LM as a purse.
Subsequent gating adds $3.64$ to the logit of \emph{clock}, which moves \emph{clock} from rank 2 to rank 1 and \emph{purse} from rank 1 to rank 4.
The correction is therefore both effective and attributable: we can name the concept responsible and point to the patches on which it fired.
No baseline that corrects in a logit difference can produce this account.

\subsection{Ablations}

\begin{table}[t]
\centering
\begingroup\small
\setlength{\tabcolsep}{3pt}
\begin{tabular}{lcc}
\toprule
Configuration & CHAIR $\downarrow$ & Cover $\uparrow$ \\
\midrule
Vanilla model, $\alpha = 0$ & 7.26\textsubscript{\textpm0.47} & 63.16\textsubscript{\textpm0.62} \\
\midrule
\multicolumn{3}{l}{\emph{Reliability weight}} \\
\quad $w_j = 1$, no cleaning & 7.14\textsubscript{\textpm0.30} & 63.75\textsubscript{\textpm0.63} \\
\quad $w_j = c_j$, substrate only & 7.10\textsubscript{\textpm0.31} & 65.14\textsubscript{\textpm0.63} \\
\quad $w_j = 1 - \rho_j$, specificity only & 6.92\textsubscript{\textpm0.34} & 65.82\textsubscript{\textpm0.61} \\
\quad $w_j = c_j (1 - \rho_j)$, SaySee & \bfseries 6.16\textsubscript{\textpm0.42} & \bfseries 67.77\textsubscript{\textpm0.62} \\
\midrule
\multicolumn{3}{l}{\emph{Semantic control, substituted inventory $\Phi$}} \\
\quad Shuffled feature labels & 7.42\textsubscript{\textpm0.35} & 64.07\textsubscript{\textpm0.62} \\
\quad $\Phi$ from an unrelated image & 8.31\textsubscript{\textpm0.42} & 64.27\textsubscript{\textpm0.63} \\
\quad Gaussian $\Phi$ of matched norm & 9.07\textsubscript{\textpm0.80} & 65.04\textsubscript{\textpm0.64} \\
\bottomrule
\end{tabular}

\endgroup
\caption{
Ablations on AMBER-generative with LLaVA-NeXT-Vicuna-7B at the reported $\alpha = 4$.
The upper block removes one or both terms of the reliability weight of \cref{eq:reliability-weight}.
The lower block keeps the full weight and replaces the image feature inventory $\Phi$ with a semantically wrong one of comparable scale.
The appendix repeats every row on COCO-caption CHAIR.
}
\label{tab:ablation}
\end{table}

To validate the effect of the reliability weights, $w_j = c_j (1 - \rho_j)$, we remove each of the two terms in turn in the upper block of \cref{tab:ablation}.
With no cleaning at all the gate barely improves on the vanilla model, which shows that a vocabulary alone is too noisy to gate on.
Either term alone recovers part of the gain, and on hallucination the full product recovers substantially more than the sum of the two, showing the terms are complementary.

Finally, a gate that adds a well-scaled vector to the logits might help for reasons unrelated to what the features mean.
To exclude this, we keep the entire pipeline of SaySee and replace only the feature inventory $\Phi$ in the lower block of \cref{tab:ablation}.
This is done once with feature labels shuffled so that each concept is attached to the wrong feature, once with the inventory computed from an unrelated image, and once with a random Gaussian vector matched in norm.
Every substitution loses most or all of the improvement, and all three land at or above the vanilla model's hallucination rate.
The correction therefore depends on the inventory being a true reading of this image, which is what our interpretability claims.

\section{Limitations}

We note three limitations of our design and scope.
First, our empirical and interpretability validation targets object concepts in descriptive generation, leaving attributes, relations, and text-rich reasoning to future work.
Second, static image-level gating over subwords can leak promotion onto related words regardless of local context, motivating prefix-conditioned whole-word affinity.
Third, excessive gating strength trades grounding off against instruction following, and our length heuristic primarily serves as a label-free default for captioning.

\section{Conclusion}

We treated vision-language hallucination as a failure of cross-modal coherence, and we showed that this coherence can be measured explicitly at each decoding step once an interpretable vocabulary spans both modalities.
SaySee builds that vocabulary from a frozen VLM's own visual activations without labels, reads it as a sensor of what an image contains, and reshapes the output distribution to agree with it in a single forward pass.
It lowers hallucination and raises coverage together across four models and two generative benchmarks, outperforming seven decoding-time baselines while its operating point is chosen without access to any metric, with each token promotion traceable to named features and patches.

The signal SaySee computes is more general than the use we made of it.
We see this as a step toward multimodal systems that not only state what they \emph{see}, but also \emph{say} why they believe they see it.

\clearpage
\appendix
\setcounter{secnumdepth}{1}
\section{Details on Decoding-Time Mitigation Methods}

This section expands the summary table in the main text, which positions each method according to four properties.
\emph{SAE} marks whether the method relies on a sparse autoencoder.
\emph{Compatible} marks whether the method applies to all four evaluated models without significant architectural modification.
\emph{Label-free} marks whether the method needs no labeled or hallucination-annotated data.
\emph{Single-pass} marks whether the method adds no forward pass or search beyond one standard decoding pass.
A summarized categorization of the contrastive mechanisms is provided in \cref{tab:contrastive-methods}.

\paragraph{Non-SAE methods.}
VCD \citep{leng2024MitigatingObjectHallucinations}, DoLa \citep{chuang2024DoLaDecodingContrasting}, DeCo \citep{wang2025MLLMCanSee}, and OPERA \citep{huang2024OPERAAlleviatingHallucination} operate on logits or attention and require no labeled data.
They differ in inference cost.
VCD contrasts the output distribution with that of a corrupted image, thus requiring a second forward pass at each step.
OPERA monitors attention during beam search, which depends on maintaining several candidate sequences.
DoLa and DeCo hook into multiple intermediate layers during a single forward pass and select the target layer before adjusting the final logits, which incurs latency.

SHARP \citep{wu2025SHARPSteeringHallucination}, VTI \citep{liu2025ReducingHallucinationsLarge}, and VISTA \citep{li2025HiddenLifeTokens} act on the hidden states, adding steering vectors during decoding to control the model.
SHARP derives its direction from paired faithful and hallucinated generations, and therefore depends on hallucination-annotated data.
VTI builds its direction from both modalities by masking random image patches on the vision side and contrasting labeled synthetic prompts on the text side, so it also requires labels for the text contrast.
VISTA, in contrast, needs no labels; it contrasts a prompt that includes the image with one that omits it and steers the last token representation toward the image-conditioned difference.
The official release uses a multi-pass implementation, but we adopt the optimization suggested in the paper, making it single-pass instead.

OPERA is one of the baselines we cannot apply to all four models without significant modification.
Both of its mechanisms rewind the key-value cache during decoding.
The over-trust penalty peeks at each candidate token with an extra forward and undoes that write at every step, and the retrospection rollback returns the decode to an earlier anchor position.
Qwen3.5-4B is a hybrid model whose majority of layers use linear attention, which stores a compressed recurrent state in place of a per-token key-value history.
A recurrent state has no position axis to truncate, so the standard decoding cache leaves these layers unchanged when asked to rewind, and the per-step candidate peek silently advances the state it was meant to restore.
A faithful and affordable port would require checkpointing and restoring each linear-attention layer's fixed-size recurrent state, a mechanism that the standard decoding cache does not expose.
We consider this bespoke path out of scope and mark OPERA incompatible, reporting results only on LLaVA-NeXT-Vicuna-7B, Gemma-4-E4B-it, and InternVL3.5-8B.

\begin{table*}[t]
\centering
\begin{tabular}{@{}lllc@{}}
\toprule
\textbf{Method} & \textbf{Contrast Axis} & \textbf{Mechanism} & \textbf{Labels Needed?} \\
\midrule
VCD \citep{leng2024MitigatingObjectHallucinations}    & Image corruption        & Contrastive decoding & No \\
CNS \citep{lyu2026InterpretableHallucinationAnalysis} & Image corruption        & SAE analogy of VCD   & No \\
\addlinespace
SHARP \citep{wu2025SHARPSteeringHallucination}        & Hallucination presence  & Steering vector      & Yes \\
SAVE \citep{park2026SparseAutoencoderDrivenVisual}    & Hallucination presence  & SAE analogy of SHARP & Yes \\
\addlinespace
DoLa \citep{chuang2024DoLaDecodingContrasting}        & Layer depth             & Contrastive decoding & No \\
DeCo \citep{wang2025MLLMCanSee}                       & Layer depth             & Contrastive decoding & No \\
\addlinespace
VTI \citep{liu2025ReducingHallucinationsLarge}        & Image corruption + text & Steering vector (image and text) & Yes (text side) \\
VISTA \citep{li2025HiddenLifeTokens}                  & Image presence          & Steering vector (last token) & No \\
\bottomrule
\end{tabular}
\caption{Categorization of decoding-time contrastive VLM hallucination mitigation methods.}
\label{tab:contrastive-methods}
\end{table*}

\begin{table*}[t]
\centering
\begin{tabular}{@{}lcccc@{}}
\toprule
 & LLaVA-NeXT-Vicuna-7B & Gemma-4-E4B-it & Qwen3.5-4B & InternVL3.5-8B \\
\midrule
Activation width $d$ & 4096 & 2560 & 2560 & 4096 \\
Dictionary size $m$ & 4096 & 2560 & 5120 & 8192 \\
Expansion & $\times1$ & $\times1$ & $\times2$ & $\times2$ \\
Active features per token $k$ & 10 & 100 & 50 & 50 \\
SAE parameters (M) & 33.6 & 13.1 & 26.2 & 67.1 \\
Share of VLM parameters (\%) & 0.48 & 0.16 & 0.56 & 0.79 \\
\addlinespace
Injection amplitude grid $a$ & $\{5, 10, \dots, 30\}$ & $\{50, 100, \dots, 250\}$ & $\{1, 2, \dots, 10\}$ & $\{50, 100, \dots, 250\}$ \\
Substrate threshold $\tau$ & 0.691 & 0.384 & 0.458 & 0.552 \\
\bottomrule
\end{tabular}

\caption{
Per-model sensor configuration.
The upper block describes the sparse autoencoder, while the lower block covers the interpretation and calibration settings.
}
\label{tab:sensor-config}
\end{table*}

\paragraph{SAE methods.}
CNS \citep{lyu2026InterpretableHallucinationAnalysis}, SAVE \citep{park2026SparseAutoencoderDrivenVisual}, SSL \citep{hua2025SteeringLVLMsSparse}, and our method all employ a sparse autoencoder and act in its feature space.

CNS and SAVE port an existing contrastive recipe into that space.
CNS is the SAE analogue of VCD, corrupting the image and contrasting the resulting feature activations, so it stays label-free but pays for a second forward pass through the vision module.
SAVE is the SAE analogue of SHARP, building a steering direction from faithful and hallucinated examples, so it stays supervised.

SSL and our method both build on a sparse autoencoder, but they use it in different ways, and this leads to a difference in how far each one travels across models.
SSL selects two SAE features with labeled faithful and hallucinated examples, following a procedure close in spirit to the other contrastive baselines, and then reuses that same pair of features across all models at evaluation time.
Setting aside how well features found on one backbone are expected to describe another, reusing a fixed pair is only directly possible when the backbones share a residual width, since a feature is a direction in that space.
In our study, the Gemma-4-E4B-it and Qwen3.5-4B backbones differ in width from the model from which the features were extracted.
As a result, the published features do not transfer to them, disqualifying SSL and making it the other baseline that cannot apply to all models.
One could in principle train fresh SAEs on each backbone and extract a comparable pair, but that step lies outside the scope of the SSL paper and would turn SSL into a supervised method redundant with SAVE's spirit.
We therefore report SSL on the models where its released features apply and mark it incompatible elsewhere.

Our method instead reads the image's SAE feature activations as a label-free sensor and reshapes the output distribution to agree with them.
Because the model itself is queried beforehand rather than contrasted or steered, our approach requires no labeled data, adds no forward pass, and easily transfers to all backbones.

\begin{table*}[t]
\centering
\begin{tabular}{@{}llll@{}}
\toprule
\textbf{Method} & \textbf{Hyperparameter} & \textbf{Values} & \textbf{Setting} \\
\midrule
VCD & $\alpha$ & $\{0.25, 0.5, 0.75, 1\}$ & all \\
 & $\beta$ & 0.1 & all \\
 & noise step & $\{500, 999\}$ & all \\
\addlinespace
OPERA & scale & 50 & LLaVA, Gemma, InternVL \\
 & threshold & 15 & LLaVA, Gemma, InternVL \\
 & candidates & 5 & LLaVA, Gemma, InternVL \\
 & beams & 2 & LLaVA \\
 &  & 5 & Gemma, InternVL \\
\addlinespace
DoLa & layer bucket & $\{\texttt{high}, \texttt{low}\}$ & all \\
 & rep.\ penalty & 1.2 & all \\
\addlinespace
DeCo & $\alpha$ & $\{0.1, 0.2, 0.3, 0.4, 0.5, 0.6\}$ & all \\
 & top-$p$ & 0.9 & all \\
 & top-$k$ & 20 & all \\
\addlinespace
SSL & $\alpha$ & $\{0.2, 0.4, 0.6, 0.8, 1\}$ & all \\
 & layer & $\{7, 15, 30\}$ & LLaVA \\
 &  & $\{8, 17, 34\}$ & InternVL \\
\addlinespace
CNS & $\lambda$ & $\{0.5, 1, 5\}$ & all \\
 & noise step & $\{300, 500, 800\}$ & all \\
 & fire-rate cut & 0.99 & all \\
\addlinespace
VISTA & $\lambda$ & $\{0.05, 0.1, 0.15\}$ & all \\
 & SLA $\alpha$ & $\{0.1, 0.2, 0.3\}$ & all \\
 & SLA layers & \texttt{26-30} & LLaVA, Qwen \\
 &  & \texttt{36-40} & Gemma \\
 &  & \texttt{30-34} & InternVL \\
\midrule
SaySee & $\alpha$ & 4 & LLaVA \\
 &  & 9  & Gemma \\
 &  & 4  & Qwen, COCO-cap CHAIR \\
 &  & 5  & Qwen, Amber-g \\
 &  & 7  & InternVL, COCO-cap CHAIR \\
 &  & 9  & InternVL, Amber-g \\
\bottomrule
\end{tabular}

\caption{
The hyperparameter grid for each method, which was swept combinatorially in the main experiment.
Each baseline is reported at its label-optimal point within this grid, while SaySee is reported at the strength chosen by the label-free length criterion.
}
\label{tab:sweep-grid}
\end{table*}

\section{Details on Sensor Construction and Interpretation}

This section expands the offline pipeline that produces the coherence sensor, covering activation extraction, sparse autoencoder training, the generation-as-interpretation step that names each feature, and the two weights that clean the resulting vocabulary.
\cref{tab:sensor-config} collects the per-model settings.

\paragraph{Activation extraction.}
Every sensor reads the frozen VLM at the point where visual patches enter the language model, which differs by architecture.
LLaVA-NeXT and InternVL3.5 expose a separate multimodal projector, and its output is the space we train on.
Gemma-4 exposes a vision embedding module whose output already lives in the language model's residual space.
Qwen3.5 has no separate projector, since its patch merger is fused into the vision tower, and we hook the merger.
The corpus is the images of COCO train2017.
Only the pixels are read, and no annotation of any kind enters the pipeline at any stage.

For LLaVA-NeXT, Gemma-4, and Qwen3.5 the activations are cached to chunked \texttt{safetensors} shards once and reused.
InternVL3.5 splits an image into up to twelve tiles at its native resolution, which would push the cached corpus past four terabytes.
Therefore, we disable tiling on InternVL.

\paragraph{Sparse autoencoder training.}
Each sensor is a BatchTopK autoencoder \citep{bussmann2024BatchTopKSparseAutoencoders} trained with SAELens \citep{bloom2024saetrainingcodebase} and converted to a JumpReLU encoder \citep{rajamanoharan2024JumpingAheadImproving} for inference, as is typical for BatchTopK SAEs.
Inputs are normalized to unit expected norm, and training minimizes reconstruction error under the BatchTopK constraint, which fixes the average number of active features per token at $k$ across a batch.
All four models share the same schedule: $259{,}943{,}232$ activation tokens, batches of $4096$ tokens, Adam with $\beta = (0.9, 0.999)$, a learning rate of $10^{-4}$ under cosine annealing and $500$ warmup steps, and float32 throughout.
Features that stop firing for $1000$ steps are tracked over a $2000$-step window and revived, which keeps the dictionary from collapsing onto a small active subset.
No early stopping, per-model schedule, or learning-rate search is performed, and the reconstruction loss of every sensor flattens at roughly a third of the token budget.
Only $k$ and the expansion factor vary across models, chosen so that explained variance lands near $90\%$, and both are reported in \cref{tab:sensor-config}.

\paragraph{Naming features by generation.}
The labeling step amplifies one feature at a time inside an image that contains conceptually nothing, and reads back what the model then claims to see.
We use three substrates: a uniform gray field, a uniform white field, and a zeroed pixel tensor.
Gray is the closest to a zero activation after the processor's normalization, while white and the zeroed tensor give two further vantage points, and a concept that survives all three is unlikely to be an artifact of any one of them.
Insufficient steering leaves the caption describing the substrate, while excessive steering drives the model into collapse, causing it to no longer track the feature.
Therefore, for each feature, we sweep a series of injection amplitudes, as listed per model in \cref{tab:sensor-config}, because the amplitude at which a concept becomes legible varies across models.
At every amplitude the model answers a single fixed prompt with at most $40$ new tokens, once per substrate.

The resulting caption grid is summarized into a label by a language model judge.
The judge sees the captions grouped by amplitude and is instructed to locate the intermediate stage at which a coherent concept has emerged but collapse has not yet set in, then to emit a noun phrase of at most five words together with a confidence.
\Cref{lst:staged-judge} gives the prompt verbatim.
Distinct unsteered captions are sampled from the same caption grid and truncated to their first sentence, which supplies what the model says about each substrate when nothing is amplified.
The judge reads only text the VLM produced about its own features and never sees an image, ensuring no visual supervision enters through this route.

We employ a locally hosted Qwen3.5-9B model \citep{qwen3.5} at temperature $0$ as the judge throughout the interpretation pipeline to ensure consistency.
However, we note that an extra model is not necessary; the model on which the SAE is trained can also be used for summarization of its own features.

\paragraph{The substrate-clean weight.}
A label such as \emph{gray field} tells us the amplified feature failed to produce a concept, and promoting the tokens that spell it would inject noise into the vocabulary.
We detect this by comparison against a substrate set $S$.
The set is seeded with short phrases naming the failure modes the judge falls back on, including \emph{texture}, \emph{solid color}, \emph{blank image}, \emph{smooth gradient}, and \emph{woven pattern}, and is then extended in a label-free way.
Any label that appears on at least five features and already matches a seed phrase at cosine $0.4$ or above is added, which captures paraphrases the seed list missed while preserving legitimately repeated concepts.

Labels and substrate phrases are embedded with a fixed sentence encoder, all-MiniLM-L6-v2 \citep{all-MiniLM-L6-v2}, and each feature is scored by its closest match,
\begin{equation}
\mathrm{cos}_j = \max_{s \in S} \cos\big(e(y_j),\, e(s)\big) .
\end{equation}
The affine sigmoid of the main text is
\begin{equation}
c_j= 1 / \left(1+\exp(-\kappa(\tau-\mathrm{cos}_j))\right), \qquad \kappa = 15 ,
\end{equation}
where a feature sitting $0.2$ below $\tau$ keeps roughly $95\%$ of its weight, a feature $0.2$ above keeps roughly $5\%$, and a feature at $\tau$ keeps half.
The slope is shared across models, and only the center $\tau$ is calibrated per model.

Calibration uses a second judge that reads a label in isolation and answers whether it names a recognizable subject or merely describes the properties of an empty image, with the prompt given in \cref{lst:realism-judge}.
We draw a stratified sample of $200$ features, spread evenly over five buckets of $\mathrm{cos}_j$ so that the region near the decision boundary is well covered, and take the threshold that maximizes agreement between the cosine rule and the judge's verdict over a $101$-point grid.
The resulting centers appear in \cref{tab:sensor-config}.
Calibration is applied once and is not tuned against any benchmark metric.

\paragraph{The specificity weight.}
The second term measures how selective a feature is.
We pass the corpus through the frozen vision path, max-pool each image's code across patches, and record the fraction of the images on which each feature is active.
This fire rate $\rho_j$ needs no labels, and the specificity $1 - \rho_j$ fades a feature out in proportion to how often it fires everywhere.
The two terms multiply into the reliability weight $w_j = c_j (1 - \rho_j)$ carried into the affinity matrix.

\section{Details on Evaluation Protocol}

\paragraph{Baselines.}
For each baseline we sweep the hyperparameter range its authors recommend, listed in \cref{tab:sweep-grid}, taking the full combinatorial product of the values listed for a method, and report, separately for each model and benchmark, the configuration that is optimal under a weighted Pareto criterion computed on the labeled metrics.

The criterion operates in a normalized frame shared by every method within one model-benchmark panel.
We first pool the swept runs of all methods on that panel, place Tukey fences at $1.5\times$ the interquartile range on each reported metric, and take the minimum and maximum of the within-fence cloud as normalization bounds.
Each metric value is then mapped to a direction-aware goodness $\in [0,1]$ by min-max rescaling against those bounds, where $1$ always denotes the better end of an axis and values outside the fences are clamped.

Geometrically, this process selects the first configuration encountered by a line of positive slope sweeping across the normalized plane.
Therefore, the selected point is guaranteed to lie on the empirical Pareto frontier of that method's own sweep, without producing out-of-range degenerate results.

Every baseline is therefore shown at the best trade-off it can achieve with knowledge of the answers, and our own method at a choice made without them, which makes the comparison in the main text conservative instead of favorable to us.
The rows entering this selection are the same rows the Pareto figures plot.
A table entry and its point in the figure are drawn from one set of runs, and the full spread behind each selected point is visible in \cref{fig:amber-pareto-noclip,fig:coco-pareto-noclip}.

\paragraph{Query-conditional gating for POPE.}
POPE poses a closed yes-or-no question about a named object, and the answer occupies a single token, therefore a vocabulary-wide promotion bias has almost nothing to act on.
We therefore read the same sensor through a targeted rule for this benchmark.
The queried noun is parsed from the prompt, embedded with the same sentence encoder used for cleaning, and matched against the concept labels; the five best matches are retained, and their reliability-weighted activations on the image are pooled into a signed presence score.
A positive score adds $\alpha$ to the affirmative token and subtracts it from the negative one, and a negative score does the reverse.
This is a different read of the same artifact and shares the vocabulary, the weights, and the label-free construction.

\section{Additional Results}

This section reports the material deferred from the main text:
the classification benchmark POPE, the remaining metrics of the two generative benchmarks, the ablations repeated on the second benchmark, the uncropped Pareto frontiers, the two judge prompts used in the interpretation pipeline, and a wider view of the learned vocabulary.

\paragraph{POPE.}
\cref{tab:pope} reports POPE on LLaVA-NeXT-Vicuna-7B, using the query-conditional read of the sensor described earlier.
Every method except DoLa lands between $86.5$ and $89.7$ F1, a spread of just over three points across seven methods and a vanilla model, and five of the eight sit within $1.5$ points of the vanilla model.
Given the saturation, we consider the differences hard to distinguish and regard POPE as a weak instrument for evaluating the newer models.
Nevertheless, the ordering aligns with the main results: SaySee achieves the highest F1 and accuracy, followed by DeCo.

\begin{table}[t]
\centering
\begin{tabular}{lcc}
\toprule
\textbf{Method} & \textbf{F1} $\uparrow$ & \textbf{Accuracy} $\uparrow$ \\
\midrule
Vanilla & 86.51 & 87.69 \\
\midrule
VCD & 87.08 & 87.92 \\
OPERA & 86.53 & 87.70 \\
DoLa & 75.56 & 80.31 \\
DeCo & \underline{88.88} & \underline{89.33} \\
SSL & 86.62 & 87.79 \\
CNS & 86.95 & 88.03 \\
VISTA & 88.30 & 88.43 \\
\midrule
SaySee (ours) & \bfseries 89.73 & \bfseries 89.83 \\
\bottomrule
\end{tabular}

\caption{
POPE on LLaVA-NeXT-Vicuna-7B.
Every method is shown at its best point in the sweep.
The best entry in each column is bolded, and the second best is underlined.
}
\label{tab:pope}
\end{table}

\paragraph{Remaining generative metrics.}
\cref{tab:coco_extra,tab:amber_extra} report the metrics each benchmark defines beyond the pair shown in the main text.
The performance on the coarser-grained response-level metric, $\text{CHAIR}_s$, is not dominated by any single method and remains comparable to that of the vanilla models.
AMBER's cognitive-confusion subset does not have a clear ``good'' direction, which is hinted at where LMMs-Eval's definition \citep{zhang2025LMMsEvalRealityCheck} contradicts the AMBER paper \citep{wang2024AMBERLLMfreeMultidimensional}.

\begin{table*}[t]
\centering
\begin{tabular}{l S[table-format=2.2,table-number-alignment=center,detect-weight=true,detect-mode=true,table-align-text-post=false,table-space-text-post={\textsubscript{\textpm0.00}}] S[table-format=2.2,table-number-alignment=center,detect-weight=true,detect-mode=true,table-align-text-post=false,table-space-text-post={\textsubscript{\textpm0.00}}] S[table-format=2.2,table-number-alignment=center,detect-weight=true,detect-mode=true,table-align-text-post=false,table-space-text-post={\textsubscript{\textpm0.00}}] S[table-format=2.2,table-number-alignment=center,detect-weight=true,detect-mode=true,table-align-text-post=false,table-space-text-post={\textsubscript{\textpm0.00}}] S[table-format=2.2,table-number-alignment=center,detect-weight=true,detect-mode=true,table-align-text-post=false,table-space-text-post={\textsubscript{\textpm0.00}}] S[table-format=2.2,table-number-alignment=center,detect-weight=true,detect-mode=true,table-align-text-post=false,table-space-text-post={\textsubscript{\textpm0.00}}] S[table-format=2.2,table-number-alignment=center,detect-weight=true,detect-mode=true,table-align-text-post=false,table-space-text-post={\textsubscript{\textpm0.00}}] S[table-format=2.2,table-number-alignment=center,detect-weight=true,detect-mode=true,table-align-text-post=false,table-space-text-post={\textsubscript{\textpm0.00}}]}
\toprule
Method & \multicolumn{2}{c}{LLaVA-NeXT-Vicuna-7B} & \multicolumn{2}{c}{Gemma-4-E4B-it} & \multicolumn{2}{c}{Qwen3.5-4B} & \multicolumn{2}{c}{InternVL3.5-8B} \\
\cmidrule(lr){2-3} \cmidrule(lr){4-5} \cmidrule(lr){6-7} \cmidrule(lr){8-9}
 & {CHAIR\textsubscript{s} $\downarrow$} & {Recall $\uparrow$} & {CHAIR\textsubscript{s} $\downarrow$} & {Recall $\uparrow$} & {CHAIR\textsubscript{s} $\downarrow$} & {Recall $\uparrow$} & {CHAIR\textsubscript{s} $\downarrow$} & {Recall $\uparrow$} \\
\midrule
Vanilla & 32.40{\textsubscript{\textpm2.09}} & 62.32{\textsubscript{\textpm1.20}} & \multicolumn{1}{c}{\underline{39.20{\textsubscript{\textpm2.17}}}} & 63.64{\textsubscript{\textpm1.25}} & 57.80{\textsubscript{\textpm2.20}} & 72.90{\textsubscript{\textpm1.19}} & \multicolumn{1}{c}{\underline{35.20{\textsubscript{\textpm2.13}}}} & 67.49{\textsubscript{\textpm1.15}} \\
\midrule
VCD & 33.80{\textsubscript{\textpm2.11}} & \multicolumn{1}{c}{\underline{65.72{\textsubscript{\textpm1.20}}}} & 40.40{\textsubscript{\textpm2.19}} & \multicolumn{1}{c}{\underline{65.47{\textsubscript{\textpm1.24}}}} & 58.80{\textsubscript{\textpm2.21}} & \multicolumn{1}{c}{\underline{74.92{\textsubscript{\textpm1.13}}}} & \bfseries 34.60{\textsubscript{\textpm2.12}} & 68.24{\textsubscript{\textpm1.12}} \\
OPERA & \bfseries 23.80{\textsubscript{\textpm1.90}} & 53.94{\textsubscript{\textpm1.39}} & 40.20{\textsubscript{\textpm2.19}} & 64.21{\textsubscript{\textpm1.27}} & {N/A} & {N/A} & 35.80{\textsubscript{\textpm2.15}} & 65.85{\textsubscript{\textpm1.24}} \\
DoLa & 43.60{\textsubscript{\textpm2.21}} & 64.65{\textsubscript{\textpm1.20}} & 40.00{\textsubscript{\textpm2.18}} & 64.71{\textsubscript{\textpm1.17}} & 62.60{\textsubscript{\textpm2.16}} & 73.85{\textsubscript{\textpm1.17}} & 40.60{\textsubscript{\textpm2.19}} & 67.86{\textsubscript{\textpm1.10}} \\
DeCo & 26.60{\textsubscript{\textpm1.98}} & 62.00{\textsubscript{\textpm1.22}} & \multicolumn{1}{c}{\underline{39.20{\textsubscript{\textpm2.18}}}} & 65.34{\textsubscript{\textpm1.20}} & \multicolumn{1}{c}{\underline{56.00{\textsubscript{\textpm2.21}}}} & 74.54{\textsubscript{\textpm1.09}} & 37.00{\textsubscript{\textpm2.17}} & \multicolumn{1}{c}{\underline{68.56{\textsubscript{\textpm1.17}}}} \\
SSL & 29.60{\textsubscript{\textpm2.04}} & 62.82{\textsubscript{\textpm1.25}} & {N/A} & {N/A} & {N/A} & {N/A} & 35.60{\textsubscript{\textpm2.14}} & 68.05{\textsubscript{\textpm1.16}} \\
CNS & 29.60{\textsubscript{\textpm2.04}} & 63.77{\textsubscript{\textpm1.19}} & 41.00{\textsubscript{\textpm2.20}} & \multicolumn{1}{c}{\underline{65.47{\textsubscript{\textpm1.20}}}} & 59.40{\textsubscript{\textpm2.19}} & \bfseries 75.24{\textsubscript{\textpm1.14}} & 36.20{\textsubscript{\textpm2.14}} & 67.49{\textsubscript{\textpm1.16}} \\
VISTA & \multicolumn{1}{c}{\underline{26.40{\textsubscript{\textpm1.98}}}} & 62.13{\textsubscript{\textpm1.31}} & \bfseries 37.20{\textsubscript{\textpm2.15}} & 63.33{\textsubscript{\textpm1.17}} & 57.60{\textsubscript{\textpm2.20}} & 74.35{\textsubscript{\textpm1.12}} & 36.80{\textsubscript{\textpm2.17}} & 65.60{\textsubscript{\textpm1.26}} \\
\midrule
SaySee (ours) & 32.60{\textsubscript{\textpm2.10}} & \bfseries 65.85{\textsubscript{\textpm1.22}} & 43.80{\textsubscript{\textpm2.22}} & \bfseries 66.41{\textsubscript{\textpm1.21}} & \bfseries 55.80{\textsubscript{\textpm2.22}} & 74.73{\textsubscript{\textpm1.17}} & 35.80{\textsubscript{\textpm2.13}} & \bfseries 69.38{\textsubscript{\textpm1.12}} \\
\bottomrule
\end{tabular}

\caption{
Additional COCO-caption CHAIR metrics.
$\text{CHAIR}_s$ is the fraction of captions containing at least one hallucinated object, a response-level counterpart to the mention-level rate reported in the main text.
}
\label{tab:coco_extra}
\end{table*}

\begin{table*}[t]
\centering
\begin{tabular}{l S[table-format=2.2,table-number-alignment=center,detect-weight=true,detect-mode=true,table-align-text-post=false,table-space-text-post={\textsubscript{\textpm0.00}}] S[table-format=2.2,table-number-alignment=center,detect-weight=true,detect-mode=true,table-align-text-post=false,table-space-text-post={\textsubscript{\textpm0.00}}] S[table-format=2.2,table-number-alignment=center,detect-weight=true,detect-mode=true,table-align-text-post=false,table-space-text-post={\textsubscript{\textpm0.00}}] S[table-format=2.2,table-number-alignment=center,detect-weight=true,detect-mode=true,table-align-text-post=false,table-space-text-post={\textsubscript{\textpm0.00}}] S[table-format=2.2,table-number-alignment=center,detect-weight=true,detect-mode=true,table-align-text-post=false,table-space-text-post={\textsubscript{\textpm0.00}}] S[table-format=2.2,table-number-alignment=center,detect-weight=true,detect-mode=true,table-align-text-post=false,table-space-text-post={\textsubscript{\textpm0.00}}] S[table-format=2.2,table-number-alignment=center,detect-weight=true,detect-mode=true,table-align-text-post=false,table-space-text-post={\textsubscript{\textpm0.00}}] S[table-format=2.2,table-number-alignment=center,detect-weight=true,detect-mode=true,table-align-text-post=false,table-space-text-post={\textsubscript{\textpm0.00}}]}
\toprule
Method & \multicolumn{2}{c}{LLaVA-NeXT-Vicuna-7B} & \multicolumn{2}{c}{Gemma-4-E4B-it} & \multicolumn{2}{c}{Qwen3.5-4B} & \multicolumn{2}{c}{InternVL3.5-8B} \\
\cmidrule(lr){2-3} \cmidrule(lr){4-5} \cmidrule(lr){6-7} \cmidrule(lr){8-9}
 & {CHAIR\textsubscript{s} $\downarrow$} & {Cog} & {CHAIR\textsubscript{s} $\downarrow$} & {Cog} & {CHAIR\textsubscript{s} $\downarrow$} & {Cog} & {CHAIR\textsubscript{s} $\downarrow$} & {Cog} \\
\midrule
Vanilla & 42.59{\textsubscript{\textpm1.56}} & 4.63{\textsubscript{\textpm0.32}} & 42.29{\textsubscript{\textpm1.56}} & 3.03{\textsubscript{\textpm0.25}} & 63.78{\textsubscript{\textpm1.52}} & 6.44{\textsubscript{\textpm0.37}} & \bfseries 23.48{\textsubscript{\textpm1.34}} & 1.69{\textsubscript{\textpm0.20}} \\
\midrule
VCD & 51.44{\textsubscript{\textpm1.57}} & 6.21{\textsubscript{\textpm0.36}} & 45.77{\textsubscript{\textpm1.57}} & 3.47{\textsubscript{\textpm0.27}} & 65.67{\textsubscript{\textpm1.50}} & 6.60{\textsubscript{\textpm0.37}} & 25.37{\textsubscript{\textpm1.37}} & 1.85{\textsubscript{\textpm0.20}} \\
OPERA & \multicolumn{1}{c}{\underline{36.62{\textsubscript{\textpm1.51}}}} & 4.00{\textsubscript{\textpm0.29}} & 43.78{\textsubscript{\textpm1.56}} & 3.13{\textsubscript{\textpm0.26}} & {N/A} & {N/A} & 34.23{\textsubscript{\textpm1.50}} & 2.03{\textsubscript{\textpm0.21}} \\
DoLa & 64.68{\textsubscript{\textpm1.51}} & 7.17{\textsubscript{\textpm0.39}} & 47.46{\textsubscript{\textpm1.57}} & 4.14{\textsubscript{\textpm0.30}} & 71.54{\textsubscript{\textpm1.42}} & 7.78{\textsubscript{\textpm0.40}} & 25.27{\textsubscript{\textpm1.37}} & 1.79{\textsubscript{\textpm0.19}} \\
DeCo & 38.81{\textsubscript{\textpm1.54}} & 4.45{\textsubscript{\textpm0.31}} & \multicolumn{1}{c}{\underline{40.70{\textsubscript{\textpm1.55}}}} & 3.27{\textsubscript{\textpm0.27}} & \multicolumn{1}{c}{\underline{63.28{\textsubscript{\textpm1.52}}}} & 6.34{\textsubscript{\textpm0.35}} & 28.16{\textsubscript{\textpm1.41}} & 2.27{\textsubscript{\textpm0.23}} \\
SSL & 42.79{\textsubscript{\textpm1.56}} & 4.97{\textsubscript{\textpm0.33}} & {N/A} & {N/A} & {N/A} & {N/A} & \multicolumn{1}{c}{\underline{23.88{\textsubscript{\textpm1.35}}}} & 2.23{\textsubscript{\textpm0.22}} \\
CNS & \bfseries 30.05{\textsubscript{\textpm1.44}} & 3.63{\textsubscript{\textpm0.28}} & 53.93{\textsubscript{\textpm1.57}} & 4.10{\textsubscript{\textpm0.30}} & 65.07{\textsubscript{\textpm1.50}} & 6.84{\textsubscript{\textpm0.37}} & 28.86{\textsubscript{\textpm1.43}} & 2.48{\textsubscript{\textpm0.22}} \\
VISTA & 51.54{\textsubscript{\textpm1.57}} & 6.03{\textsubscript{\textpm0.35}} & \bfseries 38.11{\textsubscript{\textpm1.53}} & 3.74{\textsubscript{\textpm0.27}} & 68.86{\textsubscript{\textpm1.46}} & 8.12{\textsubscript{\textpm0.42}} & 29.35{\textsubscript{\textpm1.43}} & 2.66{\textsubscript{\textpm0.25}} \\
\midrule
SaySee (ours) & 50.25{\textsubscript{\textpm1.58}} & 6.07{\textsubscript{\textpm0.36}} & 44.78{\textsubscript{\textpm1.57}} & 3.39{\textsubscript{\textpm0.27}} & \bfseries 62.99{\textsubscript{\textpm1.52}} & 5.87{\textsubscript{\textpm0.35}} & 27.06{\textsubscript{\textpm1.40}} & 2.13{\textsubscript{\textpm0.21}} \\
\bottomrule
\end{tabular}

\caption{
Additional AMBER-generative metrics.
$\text{CHAIR}_s$ is AMBER's response-level Hal rate, the fraction of responses containing at least one hallucination, and Cog is the rate of hallucinations drawn from AMBER's cognitive-confusion set.
}
\label{tab:amber_extra}
\end{table*}

\paragraph{Ablations on the second benchmark.}
\cref{tab:ablation_coco} repeats every ablation row of the main text on COCO-caption CHAIR.
The pattern is unchanged: removing either term of the reliability weight costs most of the gain, and every substitution of the feature inventory lands near or above the vanilla hallucination rate.

\begin{table}[t]
\centering
\begin{tabular}{lcc}
\toprule
Configuration & CHAIR $\downarrow$ & Recall $\uparrow$ \\
\midrule
Vanilla model, $\alpha = 0$ & 9.84\textsubscript{\textpm0.81} & 62.32\textsubscript{\textpm1.20} \\
\midrule
\multicolumn{3}{l}{\emph{Reliability weight}} \\
\quad $w_j = 1$, no cleaning & 8.55\textsubscript{\textpm0.74} & 62.07\textsubscript{\textpm1.21} \\
\quad $w_j = c_j$, substrate only & 9.38\textsubscript{\textpm0.82} & 62.51\textsubscript{\textpm1.24} \\
\quad $w_j = 1 - \rho_j$, specificity only & 7.87\textsubscript{\textpm1.79} & 64.71\textsubscript{\textpm1.18} \\
\quad $w_j = c_j (1 - \rho_j)$, SaySee & \bfseries 5.55\textsubscript{\textpm1.17} & \bfseries 65.85\textsubscript{\textpm1.22} \\
\midrule
\multicolumn{3}{l}{\emph{Semantic control, substituted inventory $\Phi$}} \\
\quad Shuffled feature labels & 14.58\textsubscript{\textpm5.01} & 63.01\textsubscript{\textpm1.26} \\
\quad $\Phi$ from an unrelated image & 7.54\textsubscript{\textpm0.98} & 63.52\textsubscript{\textpm1.21} \\
\quad Gaussian $\Phi$ of matched norm & 8.75\textsubscript{\textpm0.84} & 64.15\textsubscript{\textpm1.20} \\
\bottomrule
\end{tabular}

\caption{
Ablations on COCO-caption CHAIR with LLaVA-NeXT-Vicuna-7B at the reported $\alpha = 4$, the companion to the AMBER-generative ablation in the main text.
}
\label{tab:ablation_coco}
\end{table}

\begin{figure*}[t]
\centering
\includegraphics[width=\textwidth]{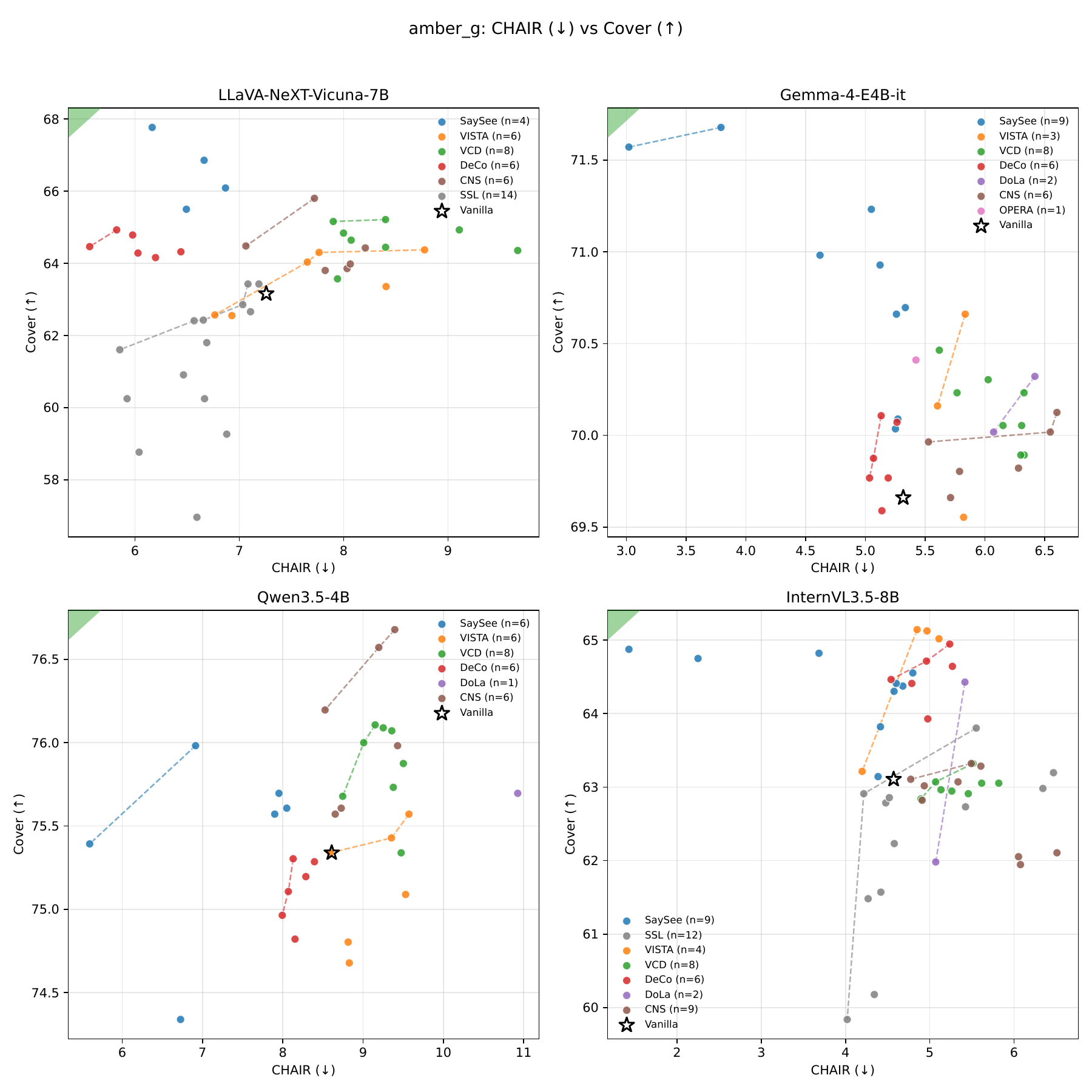}
\caption{
Hallucination against object coverage on AMBER-generative, with the swept configurations of every method plotted as points.
The upper left is better.
As on COCO-caption CHAIR, SaySee traces a frontier outside the swept region of all seven baselines on all four backbones.
Because the sensors are trained on COCO images, this frontier is an out-of-distribution result.
}
\label{fig:amber-pareto}
\end{figure*}

\begin{figure*}[t]
\centering
\includegraphics[width=\textwidth]{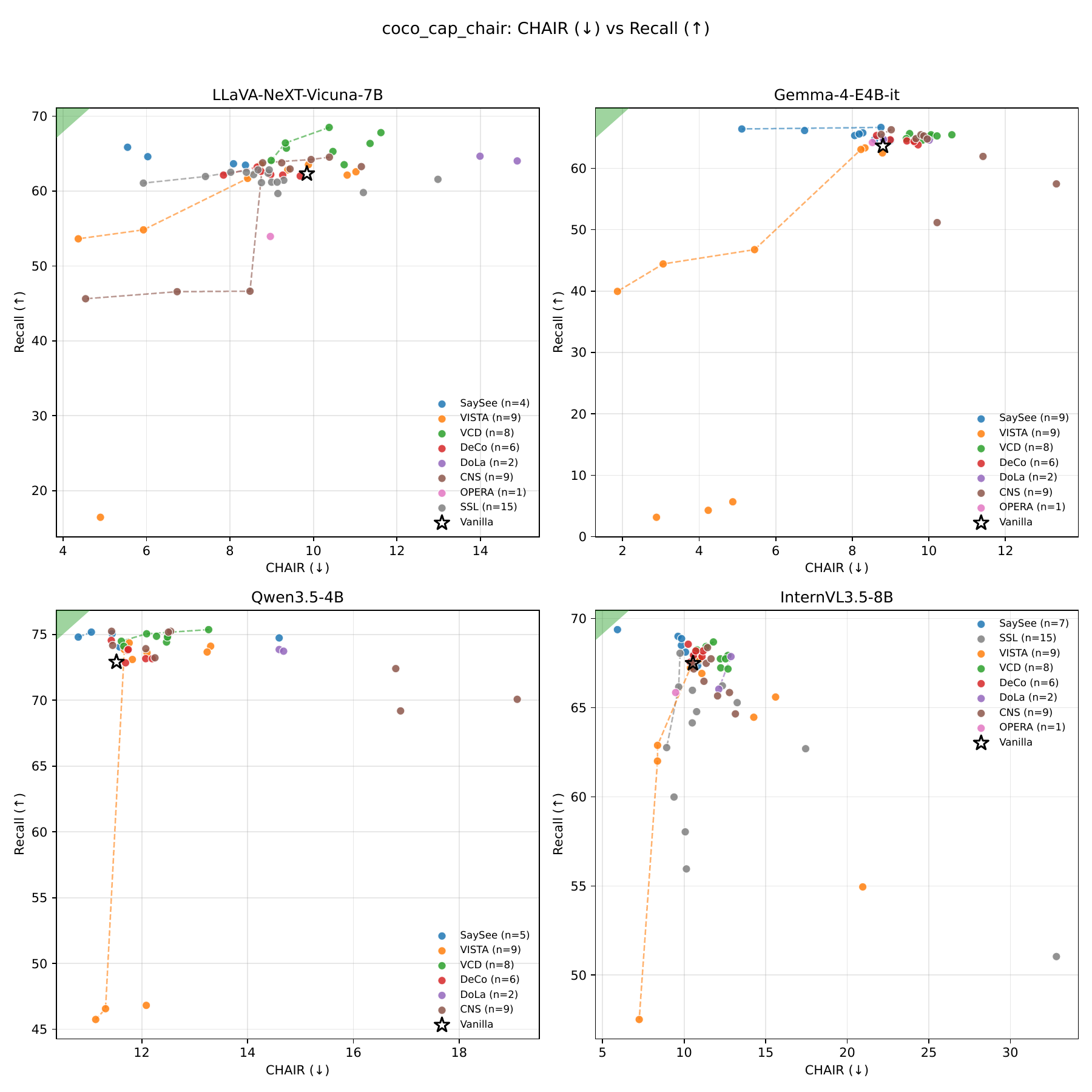}
\caption{
Uncropped version of the COCO-caption CHAIR frontier shown in the main text.
This version retains every outlying configuration, including the degenerate settings whose recall has collapsed.
}
\label{fig:coco-pareto-noclip}
\end{figure*}

\begin{figure*}[t]
\centering
\includegraphics[width=\textwidth]{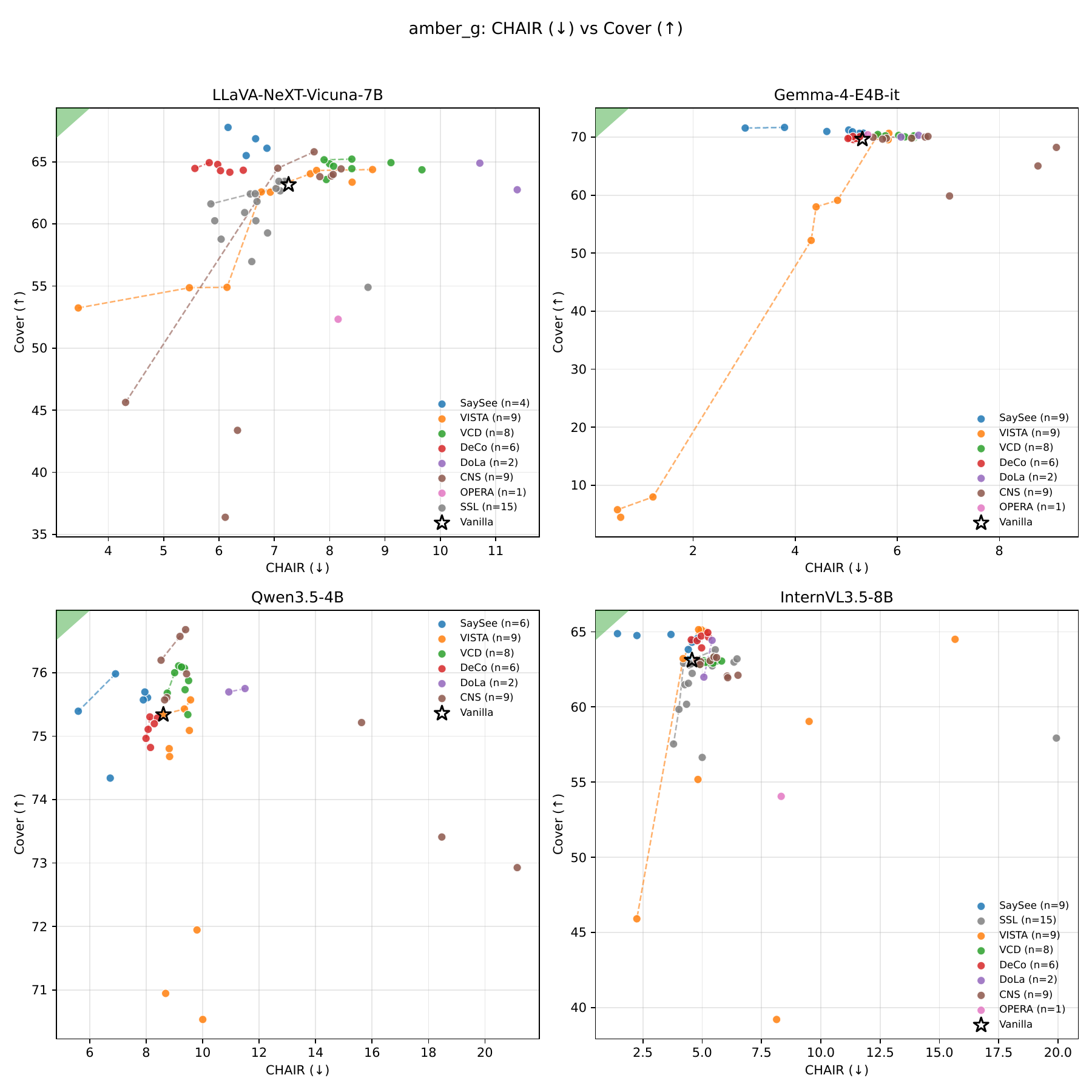}
\caption{
Uncropped version of the AMBER-generative frontier.
}
\label{fig:amber-pareto-noclip}
\end{figure*}

\paragraph{Pareto frontiers.}
\cref{fig:amber-pareto} gives the AMBER-generative counterpart of the main-text frontier, and \cref{fig:coco-pareto-noclip,fig:amber-pareto-noclip} give both frontiers with no axis cropping at all.
The uncropped panels are dominated by a small number of configurations whose recall has collapsed, which is why the main text crops, and they confirm that the crop withholds only degenerate settings.

\begin{listing*}[tb]
\caption{
The summarization judge prompt.
The judge receives the caption grid grouped by injection amplitude and returns a concept label for the feature.
}
\label{lst:staged-judge}
\begin{lstlisting}
I am analysing a feature inside a vision-language model. The model is generating captions
of an empty image while one internal feature is artificially held at a fixed strength. At
each strength, several captions are produced by varying the empty-image substrate (e.g.
gray, gaussian noise, black, white) and the text prompt. Strength 0 means the feature is
OFF (baseline); larger numbers mean the feature is forced more strongly.

As strength rises, a feature typically passes through three stages:

1. SUBSTRATE - captions describe the empty image itself (e.g. "a gray rectangle", "a blank
   image", "noise"). Same as strength 0.
2. CONCEPT - captions consistently describe a single concrete idea (object, scene,
   material, activity) that was not in the baseline. This is what we want to label. The
   same concept should persist across substrate and prompt variation within the strength
   block.
3. COLLAPSE - the feature has been over-steered. Two flavours:
   - disfluent collapse: refusals, repeated tokens, ungrammatical text, requests to upload
   an image, generic "sorry" responses, self-referential questions, etc.
   - fluent collapse: grammatical captions that no longer track the earlier-stage concept.
   Telltale sign: captions are nearly identical across DIFFERENT substrates AND DIFFERENT
   prompts within the same strength block - too consistent given the input variation, and
   often semantically discontinuous from the lower-strength captions.

Not every feature exhibits all three stages cleanly, and the strength values at which
transitions happen vary across features. Your job is to locate the CONCEPT stage if it
exists and label it. Rules:

- Anchor the label on captions from the CONCEPT stage. Captions in the SUBSTRATE or
  COLLAPSE stages are evidence for staging only, not for the label.
- If the highest-strength captions look like fluent collapse (same words regardless of
  substrate/prompt, semantically discontinuous from lower-strength captions), ignore them
  when labelling and walk down to the next strength whose captions are materially
  different from the collapsed block; that is the CONCEPT candidate. Skip past
  intermediate strengths that share the same collapsed wording.
- Do not treat a strength label as evidence by itself - collapse is decided from the
  captions, not from how large the number is. A feature that needs strong steering can
  have its CONCEPT stage at a high strength.
- If there is no clear CONCEPT stage - captions go from SUBSTRATE directly to COLLAPSE, or
  never leave SUBSTRATE - return a low confidence score (< 0.1).
- Confidence should track how unanimously the CONCEPT-stage captions point at the label
  you chose. If most CONCEPT-stage captions clearly describe the same idea, confidence is
  high; if some describe it while others describe unrelated concepts, lower confidence in
  proportion to the disagreement.
- Refusals and other generation failures are COLLAPSE evidence, not concept evidence.

Captions, grouped by strength (low -> high):

{captions_by_strength}

IMPORTANT - output rules:
- Do NOT include any reasoning, analysis, planning, or preamble before your answer.
- Your very first token must be the literal string "Concept:".
- Output exactly three lines in this format, then stop:

Concept: <1-5 word noun phrase>
Confidence: <number between 0 and 1>
Reasoning: <one short sentence>
\end{lstlisting}

\end{listing*}

\begin{listing*}[tb]
\caption{
The realism judge prompt, used to calibrate $\tau$.
It reads a single label, with no image and no activation statistics, and its verdict is the target the cosine rule is fitted against.
}
\label{lst:realism-judge}
\begin{lstlisting}
You are auditing labels assigned to features inside a vision-encoder Sparse Autoencoder.
Each label is a short phrase that was meant to describe a recognizable concept the feature
selects for.

Decide whether the label below refers to a recognizable concept (an object, scene, action,
person/animal, attribute of a real subject) or whether it merely describes the substrate /
texture / photographic properties of an empty image with no real subject.

Examples that ARE concepts:
- "person's face"
- "tennis racket"
- "pizza"
- "stop sign"
- "kitchen interior"
- "computer mouse"
- "yellow object"  (an attribute of a real subject)
- "gray cat"      (a cat - color qualifies a real subject)
- "striped tie"   (a tie - pattern qualifies a real subject)

Examples that are NOT concepts (substrate-only):
- "gray surface"
- "noise"
- "blurred image"
- "textured fabric"  (just texture, no subject)
- "grayscale photograph"
- "muted colors"
- "smooth gradient"
- "striped pattern"  (no subject identified)
- "woven or knitted pattern"

A label is a concept iff it identifies a real subject (object / scene / person / animal /
activity / attribute of a subject). It is NOT a concept if it only describes texture,
color uniformity, photographic mode, blur, pattern, or otherwise empty/structureless
visual properties.

Label to judge: "{label}"

IMPORTANT - output rules:
- Do NOT include any reasoning, analysis, planning, or preamble before your answer.
- Your very first token must be the literal string "Realistic:".
- Output exactly two lines in this format, then stop:

Realistic: yes/no
Reasoning: <one short sentence>
\end{lstlisting}

\end{listing*}

\begin{figure*}[t]
\centering
\includegraphics[height=0.845\textheight]{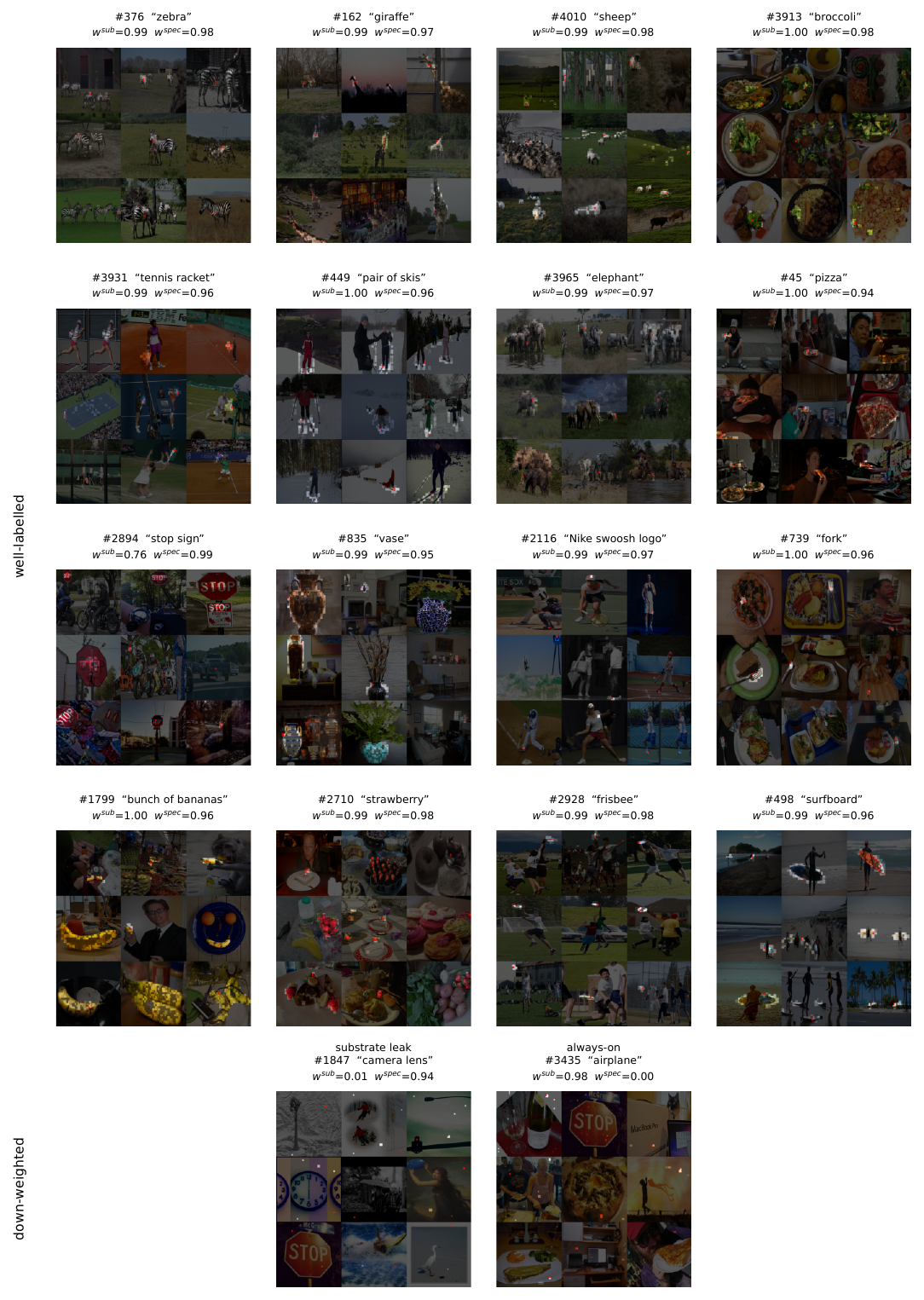}
\caption{
The learned vocabulary at breadth, extending the three features shown in the main text.
Each panel displays nine image scans that most strongly activate a given feature, with the feature's per-patch map overlaid so that areas where it does not activate are dimmed, and its single strongest patch highlighted with a red box.
The top sixteen panels are well-labeled features, and each keeps a high reliability weight.
The bottom two are the failure modes the weight removes.
The two cases isolate one term each, which is why both terms are needed.
}
\label{fig:case-gallery}
\end{figure*}

\paragraph{The vocabulary at breadth.}
\cref{fig:case-gallery} extends the three features shown in the main text to eighteen, sixteen of which the reliability weight keeps and two of which it removes.
The two rejected features are chosen to isolate one term of the weight each, which is the clearest evidence that the two terms measure different things.

\onecolumn\twocolumn
\bibliography{ZoteroExport,custom}

\begin{thebibliography}{33}
\providecommand{\natexlab}[1]{#1}

\bibitem[{Bloom et~al.(2024)Bloom, Tigges, Duong, and
  Chanin}]{bloom2024saetrainingcodebase}
Bloom, J.; Tigges, C.; Duong, A.; and Chanin, D. 2024.
\newblock SAELens.
\newblock \url{https://github.com/decoderesearch/SAELens}.

\bibitem[{Braun et~al.(2025)Braun, Eickhoff, Krueger, Bahrainian, and
  Krasheninnikov}]{braun2025UnderstandingUnReliabilitySteering}
Braun, J.; Eickhoff, C.; Krueger, D.; Bahrainian, S.~A.; and Krasheninnikov, D.
  2025.
\newblock Understanding ({{Un}}){{Reliability}} of {{Steering Vectors}} in
  {{Language Models}}.
\newblock In \emph{{{ICLR}} 2025 {{Workshop}} on {{Building Trust}} in
  {{Language Models}} and {{Applications}}}.

\bibitem[{Bricken et~al.(2023)Bricken, Templeton, Batson, Chen, Jermyn,
  Conerly, Turner, Anil, Denison, Askell, Lasenby, Wu, Kravec, Schiefer,
  Maxwell, Joseph, Tamkin, Nguyen, McLean, Burke, Hume, Carter, Henighan, and
  Olah}]{bricken2023MonosemanticityDecomposingLanguage}
Bricken, T.; Templeton, A.; Batson, J.; Chen, B.; Jermyn, A.; Conerly, T.;
  Turner, N.~L.; Anil, C.; Denison, C.; Askell, A.; Lasenby, R.; Wu, Y.;
  Kravec, S.; Schiefer, N.; Maxwell, T.; Joseph, N.; Tamkin, A.; Nguyen, K.;
  McLean, B.; Burke, J.~E.; Hume, T.; Carter, S.; Henighan, T.; and Olah, C.
  2023.
\newblock Towards Monosemanticity: {{Decomposing}} Language Models with
  Dictionary Learning.
\newblock \emph{Transformer Circuits Thread}.

\bibitem[{Bussmann, Leask, and
  Nanda(2024)}]{bussmann2024BatchTopKSparseAutoencoders}
Bussmann, B.; Leask, P.; and Nanda, N. 2024.
\newblock {{BatchTopK Sparse Autoencoders}}.
\newblock arXiv:2412.06410.

\bibitem[{Bussmann et~al.(2025)Bussmann, Nabeshima, Karvonen, and
  Nanda}]{bussmann2025LearningMultiLevelFeatures}
Bussmann, B.; Nabeshima, N.; Karvonen, A.; and Nanda, N. 2025.
\newblock Learning {{Multi-Level Features}} with {{Matryoshka Sparse
  Autoencoders}}.
\newblock In \emph{Forty-Second {{International Conference}} on {{Machine
  Learning}}}.

\bibitem[{Chuang et~al.(2024)Chuang, Xie, Luo, Kim, Glass, and
  He}]{chuang2024DoLaDecodingContrasting}
Chuang, Y.-S.; Xie, Y.; Luo, H.; Kim, Y.; Glass, J.~R.; and He, P. 2024.
\newblock {{DoLa}}: {{Decoding}} by {{Contrasting Layers Improves Factuality}}
  in {{Large Language Models}}.
\newblock \emph{International Conference on Learning Representations}, 2024:
  54158--54183.

\bibitem[{{Gemma Team}(2026)}]{team2026Gemma4Technical}
{Gemma Team}. 2026.
\newblock Gemma 4 {{Technical Report}}.
\newblock arXiv:2607.02770.

\bibitem[{Hua et~al.(2025)Hua, He, Yao, Han, Guo, Jia, and
  Fang}]{hua2025SteeringLVLMsSparse}
Hua, Z.; He, J.; Yao, Z.; Han, T.; Guo, H.; Jia, Y.; and Fang, J. 2025.
\newblock Steering {{LVLMs}} via {{Sparse Autoencoder}} for {{Hallucination
  Mitigation}}.
\newblock In Christodoulopoulos, C.; Chakraborty, T.; Rose, C.; and Peng, V.,
  eds., \emph{Findings of the {{Association}} for {{Computational
  Linguistics}}: {{EMNLP}} 2025}, 10808--10828. Suzhou, China: Association for
  Computational Linguistics.
\newblock ISBN 979-8-89176-335-7.

\bibitem[{Huang et~al.(2024)Huang, Dong, Zhang, Wang, He, Wang, Lin, Zhang, and
  Yu}]{huang2024OPERAAlleviatingHallucination}
Huang, Q.; Dong, X.; Zhang, P.; Wang, B.; He, C.; Wang, J.; Lin, D.; Zhang, W.;
  and Yu, N. 2024.
\newblock {{OPERA}}: {{Alleviating Hallucination}} in {{Multi-Modal Large
  Language Models}} via {{Over-Trust Penalty}} and
  {{Retrospection-Allocation}}.
\newblock In \emph{Proceedings of the {{IEEE}}/{{CVF Conference}} on {{Computer
  Vision}} and {{Pattern Recognition}}}, 13418--13427.

\bibitem[{Huben et~al.(2024)Huben, Cunningham, Smith, Ewart, and
  Sharkey}]{huben2024SparseAutoencodersFind}
Huben, R.; Cunningham, H.; Smith, L.; Ewart, A.; and Sharkey, L. 2024.
\newblock Sparse {{Autoencoders Find Highly Interpretable Features}} in
  {{Language Models}}.
\newblock \emph{International Conference on Learning Representations}, 2024:
  7827--7845.

\bibitem[{Leng et~al.(2024)Leng, Zhang, Chen, Li, Lu, Miao, and
  Bing}]{leng2024MitigatingObjectHallucinations}
Leng, S.; Zhang, H.; Chen, G.; Li, X.; Lu, S.; Miao, C.; and Bing, L. 2024.
\newblock Mitigating {{Object Hallucinations}} in {{Large Vision-Language
  Models}} through {{Visual Contrastive Decoding}}.
\newblock In \emph{Proceedings of the {{IEEE}}/{{CVF Conference}} on {{Computer
  Vision}} and {{Pattern Recognition}}}, 13872--13882.

\bibitem[{Li et~al.(2023)Li, Du, Zhou, Wang, Zhao, and
  Wen}]{li2023EvaluatingObjectHallucination}
Li, Y.; Du, Y.; Zhou, K.; Wang, J.; Zhao, X.; and Wen, J.-R. 2023.
\newblock Evaluating {{Object Hallucination}} in {{Large Vision-Language
  Models}}.
\newblock In Bouamor, H.; Pino, J.; and Bali, K., eds., \emph{Proceedings of
  the 2023 {{Conference}} on {{Empirical Methods}} in {{Natural Language
  Processing}}}, 292--305. Singapore: Association for Computational
  Linguistics.

\bibitem[{Li et~al.(2025)Li, Shi, Gao, Liu, Wang, Chen, Liu, Zhao, Wang, and
  Metaxas}]{li2025HiddenLifeTokens}
Li, Z.; Shi, H.; Gao, Y.; Liu, D.; Wang, Z.; Chen, Y.; Liu, T.; Zhao, L.; Wang,
  H.; and Metaxas, D.~N. 2025.
\newblock The {{Hidden Life}} of {{Tokens}}: {{Reducing Hallucination}} of
  {{Large Vision-Language Models Via Visual Information Steering}}.
\newblock In \emph{Forty-Second {{International Conference}} on {{Machine
  Learning}}}.

\bibitem[{Liu et~al.(2024)Liu, Li, Li, Li, Zhang, Shen, and
  Lee}]{liu2024llavanext}
Liu, H.; Li, C.; Li, Y.; Li, B.; Zhang, Y.; Shen, S.; and Lee, Y.~J. 2024.
\newblock LLaVA-NeXT: Improved reasoning, OCR, and world knowledge.
\newblock \url{https://llava-vl.github.io/blog/2024-01-30-llava-next/}.

\bibitem[{Liu et~al.(2023)Liu, Li, Wu, and
  Lee}]{liu2023VisualInstructionTuning}
Liu, H.; Li, C.; Wu, Q.; and Lee, Y.~J. 2023.
\newblock Visual {{Instruction Tuning}}.
\newblock In \emph{Advances in {{Neural Information Processing Systems}}},
  volume~36, 34892--34916. Curran Associates, Inc.

\bibitem[{Liu, Ye, and Zou(2025)}]{liu2025ReducingHallucinationsLarge}
Liu, S.; Ye, H.; and Zou, J.~Y. 2025.
\newblock Reducing {{Hallucinations}} in {{Large Vision-Language Models}} via
  {{Latent Space Steering}}.
\newblock \emph{International Conference on Learning Representations}, 2025:
  72402--72419.

\bibitem[{Liu and Deng(2026)}]{liu2026WhatDoesSparse}
Liu, Y.; and Deng, Z.-H. 2026.
\newblock What {{Does}} a {{Sparse Autoencoder Feature Do}}? {{A Weight-Based
  Account}}.
\newblock In \emph{The {{Fortieth Annual Conference}} on {{Neural Information
  Processing Systems}}}.

\bibitem[{Lyu et~al.(2026)Lyu, Cheng, Liu, Xu, Yan, Yang, Fang, and
  Deng}]{lyu2026InterpretableHallucinationAnalysis}
Lyu, G.; Cheng, X.; Liu, Q.; Xu, C.; Yan, J.; Yang, M.; Fang, F.; and Deng, C.
  2026.
\newblock Towards {{Interpretable Hallucination Analysis}} and {{Mitigation}}
  in {{LVLMs}} via {{Contrastive Neuron Steering}}.
\newblock arXiv:2602.00621.

\bibitem[{Pach et~al.(2025)Pach, Karthik, Bouniot, Belongie, and
  Akata}]{pach2025SparseAutoencodersLearn}
Pach, M.; Karthik, S.; Bouniot, Q.; Belongie, S.; and Akata, Z. 2025.
\newblock Sparse {{Autoencoders Learn Monosemantic Features}} in
  {{Vision-Language Models}}.
\newblock In \emph{The {{Thirty}}-Ninth {{Annual Conference}} on {{Neural
  Information Processing Systems}}}.

\bibitem[{Park et~al.(2026)Park, Yoo, Mok, and
  Yoon}]{park2026SparseAutoencoderDrivenVisual}
Park, S.; Yoo, S.; Mok, J.; and Yoon, S. 2026.
\newblock {{SAVE}}: {{Sparse Autoencoder-Driven Visual Information
  Enhancement}} for {{Mitigating Object Hallucination}}.
\newblock In \emph{Proceedings of the {{IEEE}}/{{CVF Winter Conference}} on
  {{Applications}} of {{Computer Vision}}}, 7935--7944.

\bibitem[{{Qwen Team}(2026)}]{qwen3.5}
{Qwen Team}. 2026.
\newblock {Qwen3.5}: Towards Native Multimodal Agents.
\newblock \url{https://qwen.ai/blog?id=qwen3.5}.

\bibitem[{Rajamanoharan et~al.(2024)Rajamanoharan, Lieberum, Sonnerat, Conmy,
  Varma, Kram{\'a}r, and Nanda}]{rajamanoharan2024JumpingAheadImproving}
Rajamanoharan, S.; Lieberum, T.; Sonnerat, N.; Conmy, A.; Varma, V.;
  Kram{\'a}r, J.; and Nanda, N. 2024.
\newblock Jumping {{Ahead}}: {{Improving Reconstruction Fidelity}} with
  {{JumpReLU Sparse Autoencoders}}.
\newblock arXiv:2407.14435.

\bibitem[{Rohrbach et~al.(2018)Rohrbach, Hendricks, Burns, Darrell, and
  Saenko}]{rohrbach2018ObjectHallucinationImage}
Rohrbach, A.; Hendricks, L.~A.; Burns, K.; Darrell, T.; and Saenko, K. 2018.
\newblock Object {{Hallucination}} in {{Image Captioning}}.
\newblock In Riloff, E.; Chiang, D.; Hockenmaier, J.; and Tsujii, J., eds.,
  \emph{Proceedings of the 2018 {{Conference}} on {{Empirical Methods}} in
  {{Natural Language Processing}}}, 4035--4045. Brussels, Belgium: Association
  for Computational Linguistics.

\bibitem[{SentenceTransformers(2021)}]{all-MiniLM-L6-v2}
SentenceTransformers. 2021.
\newblock all-MiniLM-L6-v2.
\newblock \url{https://huggingface.co/sentence-transformers/all-MiniLM-L6-v2}.

\bibitem[{Sun et~al.(2025)Sun, Stolfo, Engels, Wu, Rajamanoharan, Sachan, and
  Tegmark}]{sun2025DenseSAELatents}
Sun, X.; Stolfo, A.; Engels, J.; Wu, B.; Rajamanoharan, S.; Sachan, M.; and
  Tegmark, M. 2025.
\newblock Dense {{SAE Latents Are Features}}, {{Not Bugs}}.
\newblock In \emph{Advances in {{Neural Information Processing Systems}}},
  volume~38, 140252--140282. Curran Associates, Inc.

\bibitem[{Templeton et~al.(2024)Templeton, Conerly, Marcus, Lindsey, Bricken,
  Chen, Pearce, Citro, Ameisen, Jones, Cunningham, Turner, McDougall,
  MacDiarmid, Tamkin, Durmus, Hume, Mosconi, Freeman, Sumers, Rees, Batson,
  Jermyn, Carter, Olah, and
  Henighan}]{templeton2024ScalingMonosemanticityExtracting}
Templeton, A.; Conerly, T.; Marcus, J.; Lindsey, J.; Bricken, T.; Chen, B.;
  Pearce, A.; Citro, C.; Ameisen, E.; Jones, A.; Cunningham, H.; Turner, N.~L.;
  McDougall, C.; MacDiarmid, M.; Tamkin, A.; Durmus, E.; Hume, T.; Mosconi, F.;
  Freeman, C.~D.; Sumers, T.~R.; Rees, E.; Batson, J.; Jermyn, A.; Carter, S.;
  Olah, C.; and Henighan, T. 2024.
\newblock Scaling Monosemanticity: {{Extracting}} Interpretable Features from
  {{Claude}} 3 {{Sonnet}}.
\newblock \emph{Transformer Circuits Thread}.

\bibitem[{Wang et~al.(2025{\natexlab{a}})Wang, Chen, Zhang, Tian, Xu, Deng, and
  Chen}]{wang2025MLLMCanSee}
Wang, C.; Chen, X.; Zhang, N.; Tian, B.; Xu, H.; Deng, S.; and Chen, H.
  2025{\natexlab{a}}.
\newblock {{MLLM}} Can See? {{Dynamic Correction Decoding}} for {{Hallucination
  Mitigation}}.
\newblock \emph{International Conference on Learning Representations}, 2025:
  13712--13736.

\bibitem[{Wang et~al.(2024)Wang, Wang, Xu, Zhang, Gu, Jia, Wang, Xu, Yan,
  Zhang, and Sang}]{wang2024AMBERLLMfreeMultidimensional}
Wang, J.; Wang, Y.; Xu, G.; Zhang, J.; Gu, Y.; Jia, H.; Wang, J.; Xu, H.; Yan,
  M.; Zhang, J.; and Sang, J. 2024.
\newblock {{AMBER}}: {{An LLM}}-Free {{Multi}}-Dimensional {{Benchmark}} for
  {{MLLMs Hallucination Evaluation}}.
\newblock arXiv:2311.07397.

\bibitem[{Wang et~al.(2025{\natexlab{b}})Wang, Gao, Gu, Pu, Cui, Wei, Liu,
  Jing, Ye, Shao, Wang, Chen, Zhang, Yang, Wang, Wei, Yin, Li, Cui, Chen, Ding,
  Tian, Wu, Xie, Li, Yang, Duan, Wang, Hou, Hao, Zhang, Li, Zhao, Duan, Deng,
  Fu, He, Wang, He, Shi, He, Xiong, Lv, Wu, Shao, Zhang, Deng, Qi, Ge, Guo,
  Zhang, Zhang, Cao, Lin, Tang, Gao, Huang, Gu, Lyu, Tang, Wang, Lv, Ouyang,
  Wang, Dou, Zhu, Lu, Lin, Dai, Su, Zhou, Chen, Qiao, Wang, and
  Luo}]{wang2025InternVL35AdvancingOpenSource}
Wang, W.; Gao, Z.; Gu, L.; Pu, H.; Cui, L.; Wei, X.; Liu, Z.; Jing, L.; Ye, S.;
  Shao, J.; Wang, Z.; Chen, Z.; Zhang, H.; Yang, G.; Wang, H.; Wei, Q.; Yin,
  J.; Li, W.; Cui, E.; Chen, G.; Ding, Z.; Tian, C.; Wu, Z.; Xie, J.; Li, Z.;
  Yang, B.; Duan, Y.; Wang, X.; Hou, Z.; Hao, H.; Zhang, T.; Li, S.; Zhao, X.;
  Duan, H.; Deng, N.; Fu, B.; He, Y.; Wang, Y.; He, C.; Shi, B.; He, J.; Xiong,
  Y.; Lv, H.; Wu, L.; Shao, W.; Zhang, K.; Deng, H.; Qi, B.; Ge, J.; Guo, Q.;
  Zhang, W.; Zhang, S.; Cao, M.; Lin, J.; Tang, K.; Gao, J.; Huang, H.; Gu, Y.;
  Lyu, C.; Tang, H.; Wang, R.; Lv, H.; Ouyang, W.; Wang, L.; Dou, M.; Zhu, X.;
  Lu, T.; Lin, D.; Dai, J.; Su, W.; Zhou, B.; Chen, K.; Qiao, Y.; Wang, W.; and
  Luo, G. 2025{\natexlab{b}}.
\newblock {{InternVL3}}.5: {{Advancing Open-Source Multimodal Models}} in
  {{Versatility}}, {{Reasoning}}, and {{Efficiency}}.
\newblock arXiv:2508.18265.

\bibitem[{Wu et~al.(2025{\natexlab{a}})Wu, Ding, Liu, Xia, Huang, Sui, Liu, Wu,
  Wang, and Tan}]{wu2025SHARPSteeringHallucination}
Wu, J.; Ding, Y.; Liu, G.; Xia, T.; Huang, Z.; Sui, D.; Liu, Q.; Wu, S.; Wang,
  L.; and Tan, T. 2025{\natexlab{a}}.
\newblock {{SHARP}}: {{Steering Hallucination}} in {{LVLMs}} via
  {{Representation Engineering}}.
\newblock In Christodoulopoulos, C.; Chakraborty, T.; Rose, C.; and Peng, V.,
  eds., \emph{Proceedings of the 2025 {{Conference}} on {{Empirical Methods}}
  in {{Natural Language Processing}}}, 14346--14361. Suzhou, China: Association
  for Computational Linguistics.
\newblock ISBN 979-8-89176-332-6.

\bibitem[{Wu et~al.(2025{\natexlab{b}})Wu, Arora, Geiger, Wang, Huang,
  Jurafsky, Manning, and Potts}]{wu2025AxBenchSteeringLLMs}
Wu, Z.; Arora, A.; Geiger, A.; Wang, Z.; Huang, J.; Jurafsky, D.; Manning,
  C.~D.; and Potts, C. 2025{\natexlab{b}}.
\newblock {{AxBench}}: {{Steering LLMs}}? {{Even Simple Baselines Outperform
  Sparse Autoencoders}}.
\newblock In \emph{Forty-Second {{International Conference}} on {{Machine
  Learning}}}.

\bibitem[{Zaigrajew, Baniecki, and
  Biecek(2025)}]{zaigrajew2025InterpretingCLIPHierarchical}
Zaigrajew, V.; Baniecki, H.; and Biecek, P. 2025.
\newblock Interpreting {{CLIP}} with {{Hierarchical Sparse Autoencoders}}.
\newblock In \emph{Forty-Second {{International Conference}} on {{Machine
  Learning}}}.

\bibitem[{Zhang et~al.(2025)Zhang, Li, Zhang, Pu, Cahyono, Hu, Liu, Zhang,
  Yang, Li, and Liu}]{zhang2025LMMsEvalRealityCheck}
Zhang, K.; Li, B.; Zhang, P.; Pu, F.; Cahyono, J.~A.; Hu, K.; Liu, S.; Zhang,
  Y.; Yang, J.; Li, C.; and Liu, Z. 2025.
\newblock {{LMMs-Eval}}: {{Reality Check}} on the {{Evaluation}} of {{Large
  Multimodal Models}}.
\newblock In Chiruzzo, L.; Ritter, A.; and Wang, L., eds., \emph{Findings of
  the {{Association}} for {{Computational Linguistics}}: {{NAACL}} 2025},
  881--916. Albuquerque, New Mexico: Association for Computational Linguistics.
\newblock ISBN 979-8-89176-195-7.

\end{thebibliography}

\end{document}